%% file: main.tex
\documentclass[11pt]{article}
\usepackage[final]{acl}
\usepackage{times,latexsym}
\usepackage[T1]{fontenc}
\usepackage[utf8]{inputenc}
\usepackage{microtype}
\usepackage{amsmath,amssymb,bm}
\usepackage{graphicx}
\usepackage{booktabs,multirow,array,tabularx}
\usepackage{enumitem,xspace,placeins,xurl}
\providecommand{\tbd}{\textemdash}

\newcommand{\statebundle}{\textsc{StateBundle}\xspace}
\newcommand{\chain}{\ensuremath{\;\rightarrow\;}}
\newcommand{\benchmarkname}{\textsc{DC-Bench}\xspace}
\newcommand{\sg}{\operatorname{sg}}
\newcommand{\simf}{\operatorname{sim}}

\newcommand{\Pool}{\operatorname{Pool}}
\newcommand{\Norm}{\operatorname{Norm}}
\newcommand{\HierPool}{\operatorname{HierPool}}

\title{StateBundle: Cause-Centered Evidence Selection for~Agentic~Data-Center~Operations}
\input{authors}
\hypersetup{pdftitle={StateBundle: Cause-Centered Evidence Selection for Agentic Data-Center Operations},pdfauthor={Chen Zhao, Mengyuan Yu, Fan Yang, Ziren Gong, Daniele Bonacorsi}}

\begin{document}
\maketitle

\input{sections/abstract}
\input{sections/introduction}
\input{sections/related_work}

\input{sections/method_main}
\input{sections/benchmark}
\input{sections/experiment}
\input{sections/conclusion}

\input{sections/statements}

\bibliography{references}

\clearpage
\appendix
\input{appendix/supplementary}
\end{document}

%% file: authors.tex
\author{%
    Chen Zhao\textsuperscript{1}\quad
    Mengyuan Yu\textsuperscript{1,*}\quad
    Fan Yang\textsuperscript{2}\quad
    Ziren Gong\textsuperscript{1}\quad
    Daniele Bonacorsi\textsuperscript{1}\\
    \textsuperscript{1}University of Bologna, Via Zamboni 33, 40126 Bologna, Italy\\
    \textsuperscript{2}Tianjin University, 92 Weijin Road, Nankai District, Tianjin 300072, China\\
    {\small\texttt{chen.zhao5@unibo.it}\quad
    \texttt{mengyuan.yu2@unibo.it}\quad
    \texttt{eeyf@tju.edu.cn}}\\
    {\small\texttt{ziren.gong2@unibo.it}\quad
    \texttt{daniele.bonacorsi@unibo.it}}\\
    {\normalsize\textsuperscript{*}Corresponding author}%
}

%% file: sections/abstract.tex
\begin{abstract}
Autonomous data-center operations require agents to interpret heterogeneous telemetry and manage faults that propagate across physical facilities and the IT stack. In modern operational environments, redundant and fragmented telemetry complicates reasoning while increasing context and computational costs. We propose \statebundle, a hierarchical, cause-centered evidence-selection method that constructs compact observation bundles for operational agents. \statebundle selects nonredundant evidence anchors and retrieves corroborating observations through contrastive cross-modal alignment, hierarchical root-cause and propagation supervision, and task-oriented evidence-selection objectives. To enable controlled cross-layer evaluation, we further introduce \benchmarkname, a deterministic simulator-backed benchmark that couples physical facility with IT dynamics. The benchmark
contains 72 task instances spanning 18 fault mechanisms and four operational objectives. Across ten evaluated agent systems, \statebundle reduces total model-token usage per episode by 37.4--80.9\% relative to full-canonical observations, while improving task success for evaluated agents. The source code is publicly
available at \href{https://github.com/Chenz418/Intelligent-agents-for-data-center-operations}{GitHub}.
\end{abstract}

%% file: sections/introduction.tex
\section{Introduction}

Data centers underpin modern digital services and are becoming increasingly
critical to large-scale AI workloads. The rapid growth of AI infrastructure
has further increased their scale and hardware density; for example,
production LLM training systems can coordinate more than 10,000 accelerators
\citep{jiang2024megascale, grattafiori2024llama3}. As these systems grow in scale and
interdependence, faults can propagate across longer dependency chains and
manifest through increasingly distributed telemetry, making it harder to identify their causes and assess their operational impact. At the same time, the larger blast radius of failures increases the cost of delayed or
inappropriate interventions. Operating modern data centers reliably therefore becomes increasingly important and challenging. LLM-based agents offer a promising approach to
augmenting human operators and automating parts of the
observe--diagnose--act--verify loop
\citep{chen2025aiopslab,jha2025itbench, chen2025stratus}.

An agent's ability to reason about an incident depends on which evidence
reaches its context. Logs, metrics, alerts, traces, and configuration records
describe different parts of the same incident across entities and time
windows \citep{lee2023eadro,chen2025aiopslab}. Evidence of the root cause
is interspersed with repetitive records and downstream symptoms
\citep{chen2024rcacopilot}. Passing the entire history to a language model
consumes context and computation \citep{wang2024rcagent,jiang2024longllmlingua}.
The model may overlook relevant evidence in a long input \citep{liu2024lost}
and must reconcile observations from different channels.

To better align data center telemetry with the reasoning needs of language model agents, we propose \statebundle, a hierarchical, cause-centered method for selecting
evidence for language model agents. In \statebundle, we align observations across channels with
contrastive learning, then learn incident and subsystem representations
using root-cause and propagation labels. At inference time, \statebundle
selects complementary observations as anchors and groups each with
corroborating records. This gives the agent a compact context that preserves
the provenance of individual observations.

Evaluating this approach requires incidents that span both physical facilities
and the IT stack. Existing agent benchmarks focus on cloud applications,
Kubernetes, and operating systems
\citep{chen2025aiopslab,jha2025itbench,clark2026sregym}.
Even when they include hardware faults, they rarely model the feedback
between IT workloads and facility conditions. This interaction matters
because power and cooling constrain high-density AI infrastructure
\citep{shehabi20242024,go2025distributed,stojkovic2025tapas}.

\begin{figure*}[t]
    \centering
    \includegraphics[width=\textwidth]{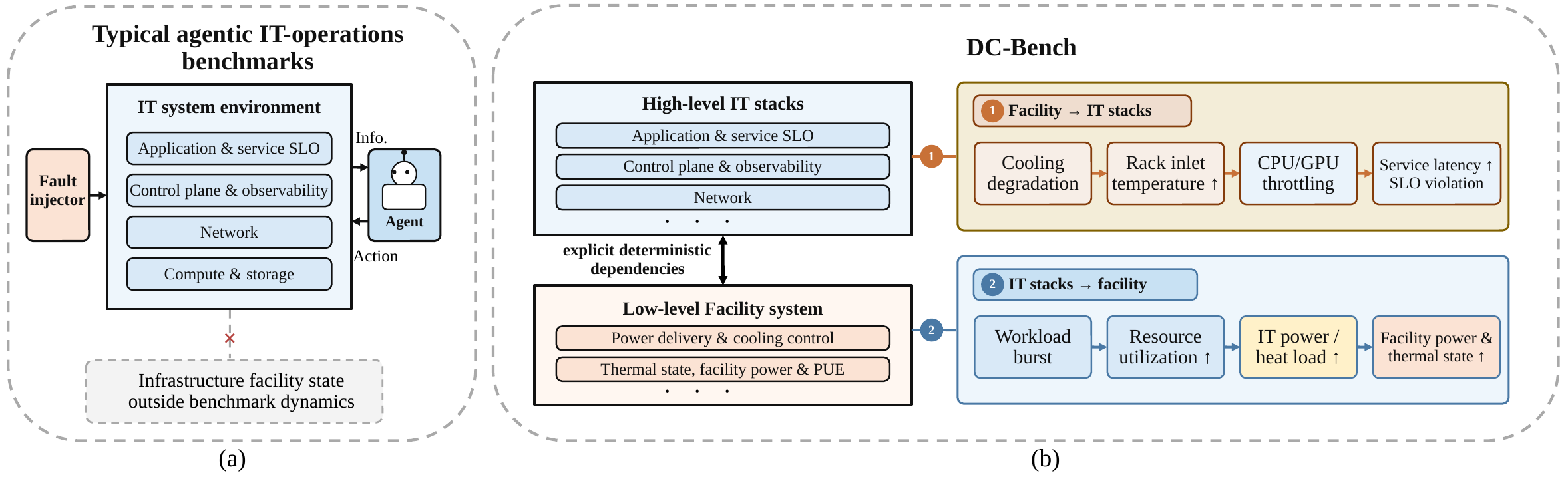}
    \caption{Comparison between typical agentic IT-operations benchmarks and \benchmarkname. (a) Existing benchmarks primarily model dynamics within the IT stack, leaving facility states outside the benchmark dynamics. (b) \benchmarkname couples facility and IT states through explicit deterministic dependencies. Two examples illustrate bidirectional cross-layer interactions: facility-side disturbances propagate to IT resource capacity and service health, while changes in IT workloads and resource utilization affect facility power consumption and thermal conditions.}
    \label{fig:benchmark_comparison}
\end{figure*}

To address these limitations, we introduce \benchmarkname, a simulator-backed benchmark that models these
dependencies explicitly (Figure~\ref{fig:benchmark_comparison}). For example,
a cooling failure can raise rack inlet temperatures, throttle processors, and
increase service latency. An agent must relate the service symptoms to the
facility records to trace the fault to its origin. The benchmark's 72 tasks
cross 18 fault mechanisms with four objectives. These are evidence-supported
fault identification (ESFI), localization, root-cause analysis (RCA), and
mitigation.

Our contributions are as follows:
\begin{itemize}
    \item \textbf{Cause-centered evidence  selection.}
    We propose \statebundle, which groups complementary anchors and supporting records into a token-budgeted input for language model agents.

    \item \textbf{Cross-layer operations benchmark.}
    We introduce \benchmarkname, a layer-coupled data-center operations benchmark that captures interactions across facility, compute, network, control-plane, and application layers.

    \item \textbf{Empirical evaluation and failure analysis.}
    Experiments show that \statebundle substantially reduces token usage across all
    evaluated agents while improving observed aggregate success. Through a systematic
    analysis of agent outcomes and failure cases, we identify recurring challenges
    in agentic data-center operations and highlight directions for future research.
\end{itemize}

%% file: sections/related_work.tex
\section{Related Work}
\label{sec:related}
\subsection{Compact Representations for Operational Telemetry}

Prior work reduces telemetry complexity at several levels. Log parsers such as
Drain replace variable-rich messages with templates, reducing within-channel
syntactic redundancy \citep{he2017drain}. Multimodal diagnostic methods then
integrate signals across channels: DiagFusion embeds multimodal service events
and reasons over dependency graphs \citep{zhang2023diagfusion}; Eadro jointly
performs anomaly detection and root-cause localization from multi-source
microservice data \citep{lee2023eadro}; and Nezha maps logs, metrics, and traces
into homogeneous events and mines event graphs for fine-grained root-cause
analysis \citep{yu2023nezha}. These systems learn model-internal
representations for task-specific diagnosis, but do not construct an
agent-facing, token-budgeted evidence state. In parallel, prompt-compression
methods such as LLMLingua prune redundant prompt tokens
\citep{jiang2023llmlingua}, while RECOMP extracts or summarizes retrieved
documents to preserve downstream language-model utility under shorter contexts
\citep{xu2024recomp}. Such methods operate on generic text rather than causal,
typed operational observations. \statebundle combines these directions: it
learns incident- and subsystem-level relevance from root-cause and
propagation-footprint supervision, separates relevance from symptom aspect, and
returns canonical observations as complementary anchors with corroborating
support under a token budget. This preserves telemetry provenance and structure
while optimizing the representation for closed-loop agent reasoning rather
than standalone diagnosis or generic text compression.

\subsection{Benchmarks for Agentic Data-Center and IT Operations}

Representative data-center simulators such as CloudSim and GreenCloud model
resource provisioning and energy-aware compute and network behavior, but are
designed to study systems and resource-management policies rather than
agent-facing incident handling
\citep{calheiros2011cloudsim,kliazovich2012greencloud}. Traditional AIOps
evaluations likewise largely assess task-specific models on collected telemetry
\citep{notaro2021aiops}. Recent work instead evaluates tool-using agents in
executable environments. AIOpsLab orchestrates cloud deployments, workloads,
fault injection, telemetry, and agent actions across the incident lifecycle
\citep{chen2025aiopslab}; ITBench broadens evaluation to SRE, security and
compliance, and FinOps scenarios \citep{jha2025itbench}; and SREGym introduces
live cloud-native scenarios with cross-stack faults, ambient noise,
metastability, and correlated failures \citep{clark2026sregym}. Cloud-OpsBench
takes a complementary reproducibility-oriented approach by replaying immutable
Kubernetes state snapshots through mocked operational tools for agentic
root-cause analysis \citep{wang2026cloudopsbench}. These benchmarks establish interactive evaluation for cloud and IT operations,
but remain primarily focused on the software and IT stack, without explicitly
coupling facility-level power and thermal dynamics with higher-level system
states in a shared incident transition model. This limitation becomes
increasingly important for AI-oriented data centers: the growing scale and
density of accelerator-based infrastructure impose substantially greater
power-delivery and thermal-management demands
\citep{meng2025astral,cho2025thermal,colangelo2026ai}. By contrast, \benchmarkname extends agentic operations evaluation beyond the software stack by modeling cross-layer data-center dynamics and explicitly coupling facility-level thermal and power conditions with higher-level compute, storage, network, control-plane, observability, and application behavior.

%% file: sections/method_main.tex
\section{StateBundle}

\begin{figure*}[t]
    \centering
    \includegraphics[width=\textwidth]{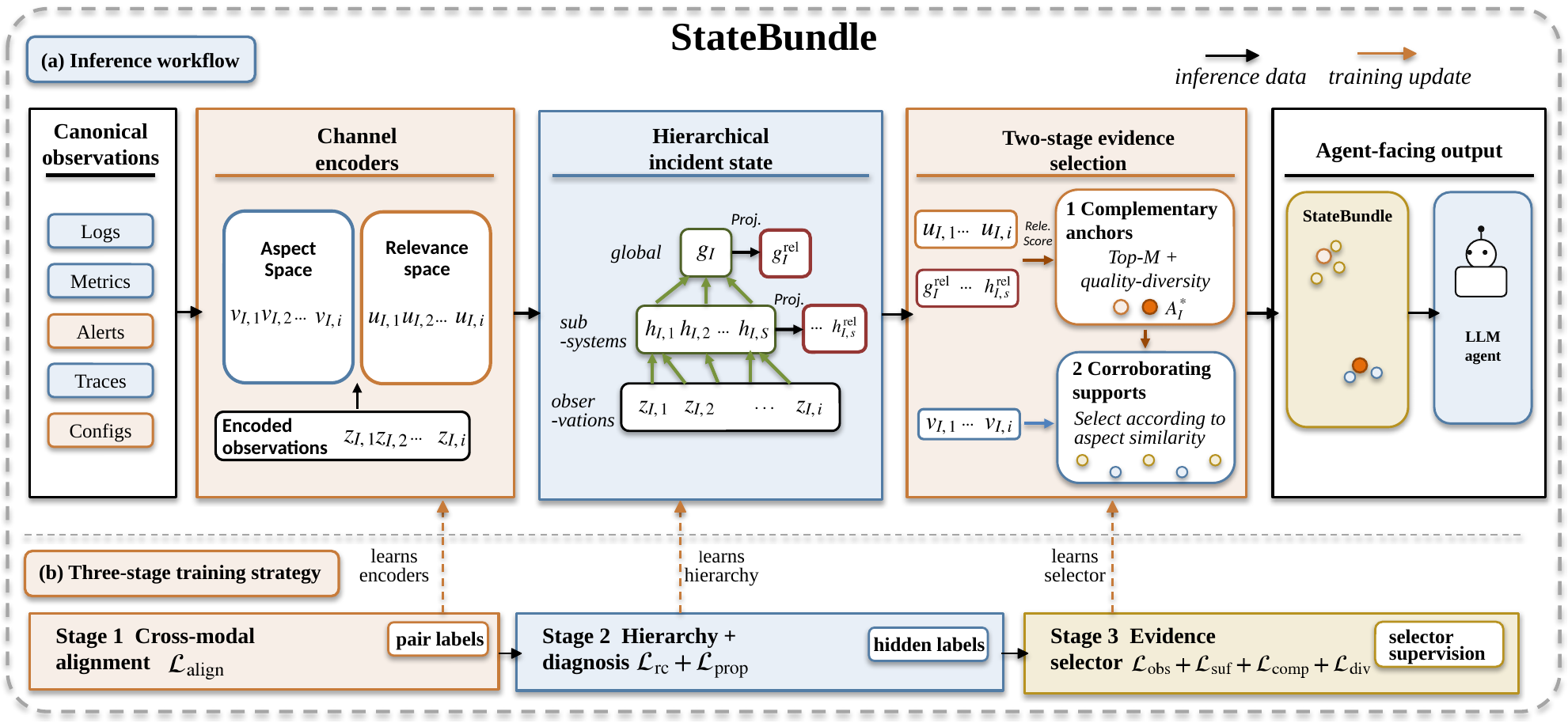}
    \caption{Framework of \statebundle}
    \label{fig:statebundle}
\end{figure*}

\statebundle uses relevance scores between high-level root-cause representations and observation-level representations to select root-cause-relevant anchors, thereby retaining pivotal observations while filtering out noisy and irrelevant telemetry. It then retrieves corroborating evidence for each anchor according to feature similarity in the learned aspect space, strengthening the evidential support for root-cause reasoning and aggregating correlated observations. \statebundle adopts a three-stage training strategy. The three stages respectively pretrain the channel encoders and align multimodal features, learn global and subsystem-level representations, and optimize root-cause relevance scoring and evidence selection. The overall framework of \statebundle is illustrated in Fig.~\ref{fig:statebundle}.

\label{sec:statebundle}
\subsection{Root-cause Anchors and Corroborating Observations Selection}

\paragraph{Modality encoding.}

Each canonical observation $o_{I,i}$, whose construction is detailed
in Appendix~\ref{app:canonicalization}, is encoded independently and projected
into the shared observation space:
\begin{equation}
    \mathbf z_{I,i}
    =
    \Norm\!\left(
        P_{c_{I,i}}f_{c_{I,i}}(o_{I,i})
    \right)
    \in\mathbb R^d.
\end{equation}
The released encoders combine a shared trainable hashed-token text embedding,
a channel-specific fixed-width numeric projection, and a shared encoding of observable metadata.
The metric encoder additionally applies a gated recurrent unit (GRU) to the robustly normalized value
sequence and its observation mask. Appendix~\ref{app:encoders} details the exact text fields, numeric feature construction, temporal preprocessing, and fusion operations used by the modality encoders.

To respectively obtain representations specialized for root-cause relevance and symptom evidence, we learn
\begin{equation}
\begin{aligned}
    \mathbf u_{I,i}&=\Norm(P_{\mathrm{rel}}\mathbf z_{I,i}),
    \\
    \mathbf v_{I,i}&=\Norm(P_{\mathrm{asp}}\mathbf z_{I,i}).
\end{aligned}
\end{equation}
The relevance embedding $\mathbf u_{I,i}$ measures consistency with the
incident root cause; $\mathbf v_{I,i}$ captures the symptom or evidence aspect.

\paragraph{Hierarchy.}

Resource metadata deterministically assigns each observation to a subsystem
$a(i)\in\mathcal S_I$. Attention pooling produces
\begin{equation}
\begin{aligned}
    \mathbf h_{I,s}
    &=
    \Pool_{\mathrm{sub}}
    \left(\{\mathbf z_{I,i}:a(i)=s\}\right),
    \\
    \mathbf g_I
    &=
    \Pool_{\mathrm{global}}
    \left(\{\mathbf h_{I,s}:s\in\mathcal S_I\}\right).
\end{aligned}
\end{equation}
The subsystem representation summarizes a local failure manifestation, whereas
the global representation summarizes incident-level evidence. A propagation
head estimates whether subsystem $s$ lies on the hidden propagation chain:
\begin{equation}
    \widehat m_{I,s}
    =
    \sigma\!\left(
    g_{\mathrm{prop}}
    \left[
    \mathbf h_{I,s}\Vert\mathbf g_I
    \Vert(\mathbf h_{I,s}\odot\mathbf g_I)
    \right]\right).
\end{equation}

To compare observations with subsystem- and incident-level context in a common
root-cause relevance space, we define
\begin{equation}
\begin{aligned}
    \mathbf g_I^{\mathrm{rel}}
    &=
    \Norm(P_g\mathbf g_I),
    \\
    \mathbf h_{I,s}^{\mathrm{rel}}
    &=
    \Norm(P_{\mathrm{sub}}\mathbf h_{I,s}),
\end{aligned}
\end{equation}
where $P_g$ and $P_{\mathrm{sub}}$ are the global and subsystem relevance
projections, respectively. Together with the observation relevance embedding
$\mathbf u_{I,i}=\Norm(P_{\mathrm{rel}}\mathbf z_{I,i})$, the retrieval score is
\begin{equation}
\begin{split}
    q_{I,i}
    ={}&
    \lambda_g\simf(\mathbf u_{I,i},\mathbf g_I^{\mathrm{rel}})
    \\ &{}+\lambda_s\simf(\mathbf u_{I,i},
                    \mathbf h_{I,a(i)}^{\mathrm{rel}})
    \\ &{}+\lambda_p\widehat m_{I,a(i)} .
\end{split}
\end{equation}
The three terms capture incident-level root-cause relevance, subsystem-level
relevance, and predicted propagation membership, respectively.

\paragraph{Complementary anchors and corroborating evidence.}
After duplicate suppression, we retain the top-$M$ observations by $q_{I,i}$
as anchor candidates. Starting from an empty anchor set $\mathcal A$, we
greedily select the feasible candidate with the largest marginal gain:
\begin{equation}
\begin{aligned}
    \Delta(i\mid\mathcal A)&=q_{I,i}-s_{\mathrm{div}}\!
      \sum_{j\in\mathcal A}r_{ij},\\
    r_{ij}&=[\simf(\mathbf v_{I,i},\mathbf v_{I,j})-\delta]_+ .
\end{aligned}
\end{equation}
Here, $s_{\mathrm{div}}$ controls the diversity penalty, $\delta$ is
the tolerated aspect similarity, and $[x]_+=\max(x,0)$.
The resulting anchor set $\mathcal A_I$ satisfies
$\sum_{i\in\mathcal A_I}\ell_{I,i}\leq B_{\mathrm{anchor}}\leq B$,
where $\ell_{I,i}$ is the estimated serialized token cost of
$o_{I,i}$. Selection stops when the maximum anchor count is reached or no
budget-feasible candidate meets the minimum-gain threshold.

For each anchor $a\in\mathcal A_I$, we rank supporting observations by proximity in aspect space. We scan candidates in order, admitting at most $K$ per anchor. We skip duplicates and candidates that exceed the remaining global budget. We update the budget after each admission so that
\begin{equation}
    \sum_{i\in\mathcal A_I}\ell_{I,i}
    +
    \sum_{a\in\mathcal A_I}
    \sum_{j\in\mathcal S_{I,a}}\ell_{I,j}
    \leq B,
\end{equation}
where $\mathcal S_{I,a}$ is the support set for $a$. The agent receives
\begin{equation}
\mathcal B_I^B=
    \{(o_{I,a},\{o_{I,j}:j\in\mathcal S_{I,a}\}):a\in\mathcal A_I\}.
\end{equation}

\paragraph{Observation retention.}
A deterministic policy runs before selection. It preserves agent-requested evidence and observations needed to verify past interventions across interaction rounds. The policy also prioritizes active high-severity alerts, alerts that identify a target, violations of service-level objectives (SLOs) or health conditions, and alert-linked records. Retained observations count toward the same budget $B$.

\subsection{Multi-Stage Training}
\label{sec:training}

We train \statebundle in three stages to separate cross-modal representation
learning, hierarchical incident supervision, and evidence selection.

\paragraph{Stage 1: cross-modal alignment.}
The modality encoders and aspect projection are trained with
\begin{equation}
    \mathcal L^{(1)}
    =
    \lambda_{\mathrm{align}}\mathcal L_{\mathrm{align}},
\end{equation}
where $\mathcal L_{\mathrm{align}}$ is a weighted multi-positive supervised
contrastive loss. Positive pairs are mined across telemetry channels when they describe a compatible local manifestation, supported by either same-entity temporal overlap or an explicit observable correlation link. Hard negatives contain confidently incompatible local manifestations, whereas
ambiguous relations are treated as neutral.

\paragraph{Stage 2: hierarchical supervision.}
Observation embeddings are pooled into subsystem representations
$\mathbf h_{I,s}$ and a global incident representation $\mathbf g_I$.
The global representation is projected by $P_g$ into the root-cause relevance
space and aligned with the correct root-cause prototype through
$\mathcal L_{\mathrm{rc}}$. In parallel, the propagation head predicts whether
each subsystem belongs to the hidden propagation footprint through $L_{\mathrm{prop}}$. We optimize
\begin{equation}
    \mathcal L^{(2)}
    =
    \lambda_{\mathrm{rc}}\mathcal L_{\mathrm{rc}}
    +
    \lambda_{\mathrm{prop}}\mathcal L_{\mathrm{prop}}.
\end{equation}

\paragraph{Stage 3: evidence selection.}
At the beginning of Stage~3, the observation and subsystem relevance
projections $P_{\mathrm{rel}}$ and $P_{\mathrm{sub}}$ are initialized from the
global relevance projection $P_g$ learned in Stage~2; $P_g$ is subsequently
frozen. The resulting relevance scores $q_{I,i}$ define soft inclusion
probabilities $\pi_{I,i}$ and normalized selection weights $\alpha_{I,i}$.

The observation-relevance objective
$\mathcal L_{\mathrm{obs}}$ encourages highly weighted observations to align
with the global relevance representation of their own incident while
discouraging alignment with incidents having different root causes. Using
$\pi_{I,i}$, we reconstruct a selected incident representation
$\mathbf g_I^{\mathrm{sel}}$ and a complementary representation
$\mathbf g_I^{\mathrm{rem}}$ from the evidence left after selection. The
Stage~3 objective is
\begin{equation}
\begin{split}
    \mathcal L^{(3)}
    ={}&
    \lambda_{\mathrm{obs}}\mathcal L_{\mathrm{obs}}
    +
    \lambda_{\mathrm{suf}}\mathcal L_{\mathrm{suf}}
    \\ &{}+
    \lambda_{\mathrm{comp}}\mathcal L_{\mathrm{comp}}
    +
    \lambda_{\mathrm{div}}\mathcal L_{\mathrm{div}}.
\end{split}
\end{equation}
Here, $\mathcal L_{\mathrm{suf}}$ encourages the selected evidence to preserve
the root-cause distribution inferred from the complete incident,
$\mathcal L_{\mathrm{comp}}$ requires removal of the selected evidence to
reduce confidence in the correct root cause, and
$\mathcal L_{\mathrm{div}}$ discourages assigning high selection weight to
observations expressing redundant symptom aspects. Complete loss definitions
and pair-mining rules are given in Appendix~\ref{app:losses}.

%% file: sections/benchmark.tex
\section{DC-Bench}
\label{sec:benchmark}

\paragraph{Cross-layer environment.}
\benchmarkname uses a deterministic discrete-time simulator for controlled
closed-loop evaluation. Its state spans facility thermal and power conditions, compute and
storage resources, network behavior, control-plane and observability state,
and application workloads. At each tick,
\begin{equation}
    \mathbf{x}_{t+1}
    =
    F_{\boldsymbol\theta}
    \left(
        \mathbf{x}_t,
        \mathbf{w}_t,
        \mathbf{f}_t,
        \mathbf{a}_t
    \right),
\end{equation}
where $\mathbf{w}_t$ is workload demand, $\mathbf{f}_t$ contains active
fault interventions, and $\mathbf{a}_t$ contains agent controls. Workload
demand determines resource utilization; utilization determines server and
rack power; IT power and cooling capacity determine thermal state; and power,
thermal, compute, network, storage, control-plane, and application conditions
jointly determine service capacity, queueing, latency, errors, and SLO status.
Actions modify these transitions through cooling, migration, throttling,
maintenance, policy, monitoring, sensor, and routing controls.

\paragraph{Executable incident tasks.}
Each episode resets a seeded environment, starts and stabilizes a workload,
and then privately injects one evaluator-owned fault. The agent iteratively
observes telemetry, advances time, applies task-permitted controls, and submits
its result. The released suite contains 72 task instances obtained by crossing
18 fault mechanisms with ESFI, localization, root-cause analysis, and
mitigation. Non-mitigation tasks expose only observation and time-advancement
operations, whereas mitigation tasks additionally expose scenario-relevant
write operations. 

\paragraph{Causal telemetry and oracle isolation.}
The agent observes canonical logs, metrics, alerts, traces, and configuration
records. For query time $t_q$ and opaque cut token $c_q$, the interface exposes
only observations whose event window ends by $t_q$, whose telemetry is
available by $t_q$, and whose availability token equals $c_q$. Agent-visible
telemetry is structurally separated from simulator-derived fault, target, and
subsystem-effect annotations. The interface also applies rack-level host
visibility and fail-closed validation against future records and forbidden
oracle fields.

\paragraph{Evaluation.}
ESFI, localization, and root-cause analysis are evaluated as binary outcomes: an episode is considered successful only if all task-specific criteria are satisfied. Mitigation requires evaluator-side recovery conditions that remain satisfied throughout a
fixed stability window. Detailed task-specific evaluation criteria are provided in Appendix~\ref{app:benchmark}.

%% file: sections/experiment.tex
\section{Experimental Design}
\label{sec:experiments}

\subsection{Experimental Setup}
\label{sec:experimental_setup}

\begin{table*}[t]
\centering
\small
\setlength{\tabcolsep}{3.5pt}
\begin{tabular*}{\textwidth}{@{\extracolsep{\fill}}llrrrrrr@{}}
\toprule
Agent & Observations & ESFI & Localize & RCA & Mitigate & Overall & Tokens \\
\midrule
\multirow{2}{*}{DeepSeek-V4-Flash-0731} & Full-Canonical & 61.1 & 83.3 & 61.1 & 29.6 & 58.8 & 755{,}587 \\
 & \statebundle & 83.3 & 74.1 & 77.8 & 27.8 & 65.7 & 206{,}742 \\
\addlinespace[2pt]
\multirow{2}{*}{GPT-5.6 Luna} & Full-Canonical & 70.4 & 88.9 & 64.8 & 59.3 & 70.8 & 203{,}239 \\
 & \statebundle & 92.6 & 83.3 & 75.9 & 61.1 & 78.2 & 110{,}878 \\
\addlinespace[2pt]
\multirow{2}{*}{Gemini 3.1 Flash-Lite} & Full-Canonical & 75.9 & 87.0 & 70.4 & 57.4 & 72.7 & 139{,}114 \\
 & \statebundle & 83.3 & 90.7 & 79.6 & 61.1 & 78.7 & \textbf{26{,}552} \\
\addlinespace[2pt]
\multirow{2}{*}{Claude Sonnet 5} & Full-Canonical & 72.2 & 94.4 & 70.4 & 37.0 & 68.5 & 136{,}477 \\
 & \statebundle & 74.1 & 96.3 & 70.4 & 53.7 & 73.6 & 54{,}246 \\
\addlinespace[2pt]
\multirow{2}{*}{GPT-5.6 Sol} & Full-Canonical & 83.3 & \textbf{98.1} & 77.8 & 64.8 & 81.0 & 336{,}910 \\
 & \statebundle & \textbf{98.1} & 92.6 & 90.7 & \textbf{68.5} & \textbf{87.5} & 77{,}388 \\
\addlinespace[2pt]
\multirow{2}{*}{Claude Opus 5} & Full-Canonical & 68.5 & 92.6 & 70.4 & 37.0 & 67.1 & 94{,}351 \\
 & \statebundle & 81.5 & 88.9 & 72.2 & 50.0 & 73.1 & 51{,}530 \\
\addlinespace[2pt]
\multirow{2}{*}{GPT-6 Astra} & Full-Canonical & 94.4 & 96.3 & 94.4 & 37.0 & 80.6 & 121{,}022 \\
 & \statebundle & 96.3 & \textbf{98.1} & \textbf{96.3} & 46.3 & 84.3 & 32{,}535 \\
\midrule
\multirow{2}{*}{Codex (GPT-5.6 Luna)} & Full-Canonical & 92.6 & 85.2 & 68.5 & 35.2 & 70.4 & 181{,}200 \\
 & \statebundle & 90.7 & 92.6 & 72.2 & 50.0 & 76.4 & 113{,}484 \\
\addlinespace[2pt]
\multirow{2}{*}{Codex (GPT-5.6 Sol)} & Full-Canonical & 83.3 & 87.0 & 79.6 & 57.4 & 76.9 & 261{,}092 \\
 & \statebundle & 88.9 & 90.7 & 83.3 & 64.8 & 81.9 & 124{,}938 \\
\addlinespace[2pt]
\multirow{2}{*}{Codex (GPT-6 Astra)} & Full-Canonical & 90.7 & 88.9 & 83.3 & 48.1 & 77.8 & 250{,}306 \\
 & \statebundle & 92.6 & 88.9 & 85.2 & 53.7 & 80.1 & 155{,}395 \\
\bottomrule
\end{tabular*}
\caption{End-to-end results on \benchmarkname. Success rates (\%) cover 54 episodes per objective and 216 overall for each agent and observation setting. Tokens are mean model tokens per episode. Bold marks the best value in each column.}
\label{tab:end_to_end}
\end{table*}

\paragraph{Data and evaluation suites.}
We train \statebundle on simulator-generated incidents whose observable
canonical telemetry and privileged labels are stored separately. The final
training, validation, and test splits contain 1,868/230/206 incidents and
7,472/920/824 active-fault snapshots, respectively. Splits are incident
disjoint, and all seeds used by the 72-task agent benchmark are excluded from
training. To evaluate out-of-distribution (OOD) generalization, we additionally
exclude a predefined set of scenario-factor values from the training data. Dataset construction and complete
statistics are reported in Appendix~\ref{app:dataset_generation}.

\paragraph{Agent baselines.}
We evaluate controlled tool-using agents backed by
DeepSeek-V4-Flash-0731, GPT-5.6 Luna, Gemini 3.1 Flash-Lite,
Claude Sonnet 5, GPT-5.6 Sol, Claude Opus 5, and GPT-6 Astra.
We additionally evaluate the black-box coding agent Codex backed by
GPT-5.6 Luna, GPT-5.6 Sol, and GPT-6 Astra. Black-box agents run in an
isolated environment and interact with the benchmark only through the
agent-visible task interface. All agents are limited to at most 20 interaction turns, and we conduct
three independent trials for each benchmark task.
Exact model configurations are
reported in Appendix~\ref{app:agent_configurations}.

\subsection{End-to-End Agent Performance}
\label{sec:end_to_end_results}
For each agent, we compare paired runs under two observation conditions: \emph{Full-Canonical}, which exposes the complete causally available canonical telemetry snapshot, and \statebundle, which constructs a compact evidence bundle from the same snapshot. We use a telemetry budget of $B=4096$ estimated tokens
for \statebundle. For each task objective, we report the success rate of each subtask across three trials, together with the overall success rate across all 72 benchmark tasks. We measure observation efficiency using token usage.

\begin{table*}[t]
\centering
\small
\setlength{\tabcolsep}{3.5pt}
\begin{tabular*}{\textwidth}{@{\extracolsep{\fill}}llrrrrrr@{}}
\toprule
Agent & Selector & ESFI & Localize & RCA & Mitigate & Overall & Tokens \\
\midrule
\multirow{4}{*}{Gemini 3.1 Flash-Lite} & \textsc{Trunc-}$B$ & 57.4 & 61.1 & 46.3 & 29.6 & 48.6 & 41{,}274 \\
 & LLMLingua-2 & 70.4 & 74.1 & 59.3 & 35.2 & 59.7 & 32{,}430 \\
 & STbase & 72.2 & 79.6 & 63.0 & 44.4 & 64.8 & 30{,}274 \\
 & \statebundle & 83.3 & 90.7 & 79.6 & 61.1 & 78.7 & 26{,}552 \\
\midrule
\multirow{4}{*}{GPT-5.6 Sol} & \textsc{Trunc-}$B$ & 55.6 & 72.2 & 44.4 & 44.4 & 54.2 & 108{,}680 \\
 & LLMLingua-2 & 72.2 & 81.5 & 63.0 & 53.7 & 67.6 & 89{,}203 \\
 & STbase & 87.0 & 81.5 & 72.2 & 50.0 & 72.7 & 85{,}471 \\
 & \statebundle & 98.1 & 92.6 & 90.7 & 68.5 & 87.5 & 77{,}388 \\
\bottomrule
\end{tabular*}
\caption{Budget-matched selection at 4,096 telemetry tokens per snapshot. We report success rates (\%) and mean model tokens per episode. All selectors use the same deterministic retention policy.}
\label{tab:token_budget_matched}
\end{table*}

\begin{figure}[t]
    \centering
    \includegraphics[width=\columnwidth]{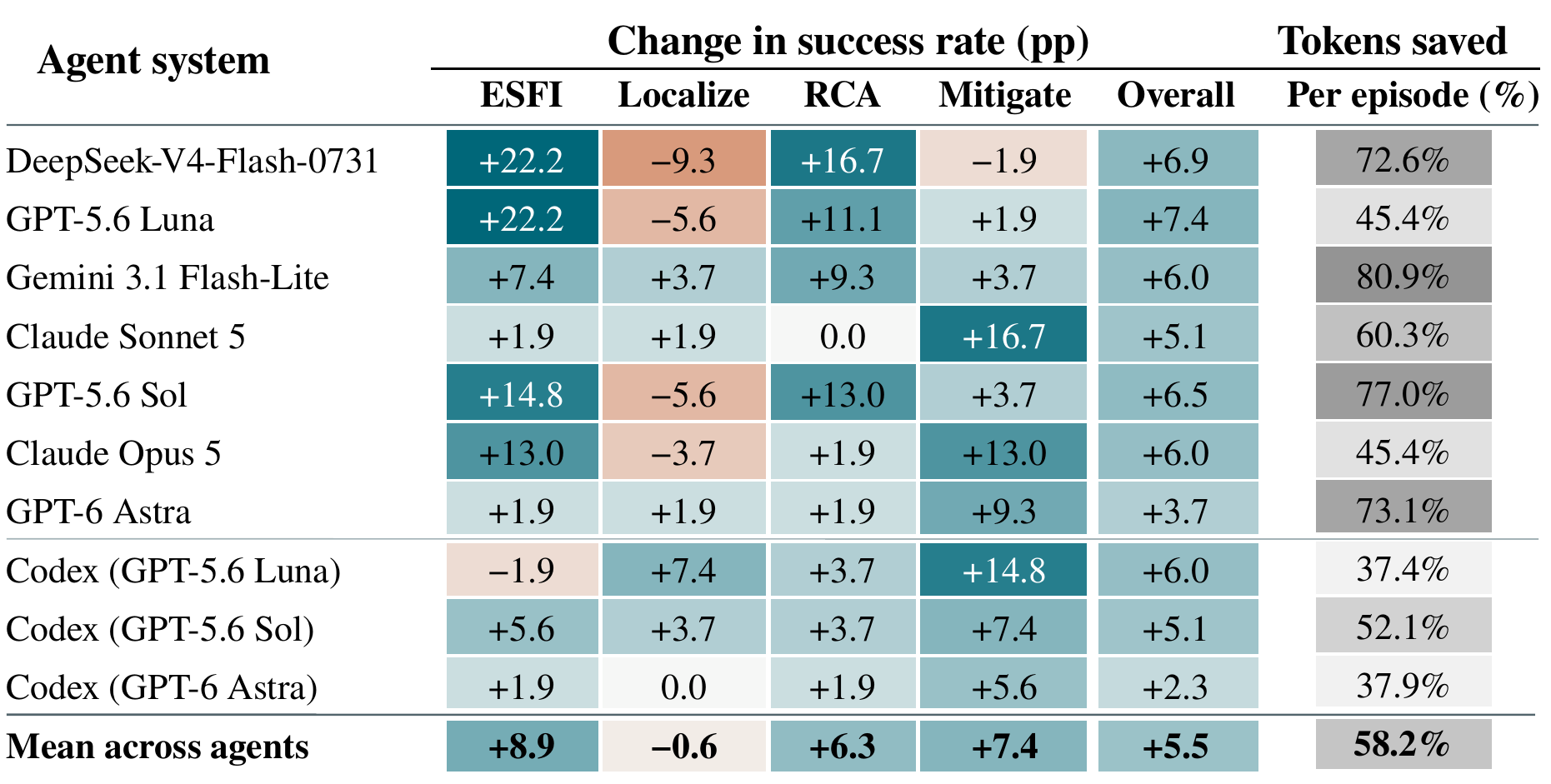}
    \caption{StateBundle versus Full-Canonical on DC-Bench.}
    \label{fig:statebundle-heatmap}
\end{figure}

As shown in Table~\ref{tab:end_to_end} and Figure~\ref{fig:statebundle-heatmap}, \statebundle substantially reduces token
usage for every evaluated agent, with reductions ranging from 37.4\% to 80.9\%
relative to the corresponding Full-Canonical condition. Beyond reducing token usage, \statebundle also improves observed aggregate success to different extents.

Our results also indicate that agent performance is not determined solely by the broad capability of the underlying language model. Claude Opus~5 performs well on broad evaluations \citep{artificialanalysis2026index} but achieves moderate success here. This is mainly due to over-inference from downstream symptoms, inadequate temporal reasoning over evolving system states, and premature termination before stable recovery is established. GPT-6 Astra also does not consistently outperform GPT-5.6 Sol. Appendices~\ref{app:high_failure_tasks} and~\ref{app:Failure for Claude} detail the failure patterns. 

\subsection{Token-Budget-Matched Evaluation}
\label{sec:efficiency_characterization}

We compare selectors under the same token cap and deterministic retention policy using GPT-5.6 Sol and Gemini 3.1 Flash-Lite. Channel-stratified truncation (\textsc{Trunc-}$B$) divides the budget equally among nonempty channels. It selects the most recent records by event end time and redistributes unused capacity until no additional record fits.

Table~\ref{tab:token_budget_matched} shows that \statebundle achieves higher success and consumes fewer model tokens per episode than \textsc{Trunc-}$B$. The same per-snapshot cap can yield different episode costs because agents may use different numbers of turns. \textsc{Trunc-$B$} remains capable of solving a subset of tasks because channel balance, recency, and the shared retention policy preserve enough information for some cases.

\begin{table*}[t]
\centering
\small
\setlength{\tabcolsep}{3.5pt}
\begin{tabular*}{\textwidth}{@{\extracolsep{\fill}}lrrrrrr@{}}
\toprule
Variant & ESFI & Localize & RCA & Mitigate & Overall & Tokens \\
\midrule
\statebundle & 90.7 & 92.6 & 72.2 & 50.0 & 76.4 & 113{,}484 \\
Without hierarchy and propagation & 72.2 & 77.8 & 57.4 & 40.7 & 62.0 & 174{,}084 \\
Without supporting observations & 88.9 & 85.2 & 64.8 & 50.0 & 72.2 & 135{,}556 \\
Without $\mathcal L_{\mathrm{obs}}$ & 87.0 & 77.8 & 74.1 & 44.4 & 70.8 & 128{,}523 \\
Without $\mathcal L_{\mathrm{suf}}$ & 81.5 & 85.2 & 64.8 & 51.9 & 70.8 & 132{,}585 \\
Without $\mathcal L_{\mathrm{comp}}$ & 94.4 & 79.6 & 55.6 & 48.1 & 69.4 & 134{,}512 \\
Without $\mathcal L_{\mathrm{div}}$ & 79.6 & 94.4 & 68.5 & 38.9 & 70.4 & 129{,}414 \\
\bottomrule
\end{tabular*}
\caption{Ablations with Codex (GPT-5.6 Luna). Success rates (\%) and mean model tokens per episode use the same evaluation protocol as Table~\ref{tab:end_to_end}.}
\label{tab:statebundle_ablation}
\end{table*}

\subsection{Comparison with Learning-based Compression Baselines}

To compare \statebundle against learning-based compression methods,
we involve two baselines: LLMLingua-2 \citep{pan2024llmlingua}
and a supervised baseline trained using the same supervision
as \statebundle, dubbed STbase. 

We adapt LLMLingua-2 \citep{pan2024llmlingua} to select complete canonical records. We aggregate the pretrained compressor's token retention probabilities within words and average the word scores for each record. We then pack records in decreasing score order under the same budget.

For STbase, we preserve the observation encoder architecture and training supervision of \statebundle while removing its hierarchical subsystem design. Further details are provided
in Appendix~\ref{app: STbase}. Both baselines apply the same deterministic observation-retention policy used by \statebundle to ensure a controlled comparison.

We evaluate LLMLingua-2, STbase, and \statebundle using GPT-5.6 Sol and
Gemini 3.1 Flash-Lite as agent backbones. As shown in
Table~\ref{tab:token_budget_matched}, \statebundle achieves higher overall
success while using fewer model tokens. For LLMLingua-2, one possible explanation for its lower performance is that
LLMLingua-2 estimates importance primarily from the semantic content available
within its bounded scoring context and does not explicitly model global
cross-observation dependencies. Furthermore, STbase underperforms \statebundle,
providing the evidence for the benefit of hierarchical subsystem modeling. 

Overall, these results suggest that hierarchical representations
and context-aware evidence selection improve the effectiveness
of compressing heterogeneous operational telemetry.

\subsection{Ablation Studies}

We ablate the subsystem hierarchy together with its propagation loss and score terms, disable support retrieval under the same budget, or remove each Stage~3 loss separately. All ablations use Codex with GPT-5.6 Luna.

Each ablation lowers overall success and increases model-token usage (Table~\ref{tab:statebundle_ablation}). Removing hierarchy and propagation supervision together yields the largest drop, from 76.4\% to 62.0\%, and increases token usage by 53.4\%. Retaining anchors alone reduces success to 72.2\%, suggesting that the retrieved observations provide complementary evidence.

\subsection{Additional analyses.}

We examine sensitivity to the per-snapshot telemetry budget
(Table~\ref{tab:token_budget_sensitivity}) and assess robustness
to stochastic workloads, missing or delayed telemetry, and
concurrent faults (Appendix~\ref{app:stress tests}).
We further evaluate the generalization of \statebundle to
held-out scenario factors and fault mechanisms (Appendix~\ref{app:ood}).
To investigate whether evidence selection responds to changes
in fault location, we relocate the injected fault between two
targets while holding all other scenario parameters fixed.
Across 50 matched scenario pairs, observations associated with
the faulted target account for 4.78\% of all available
observations and 24.48\% of selected anchors
(Figure~\ref{fig:statebundle-fault-relocation}).
This 5.12-fold enrichment suggests that \statebundle
preferentially selects evidence associated with the fault origin.

%% file: sections/conclusion.tex
\section{Conclusion}
\label{sec:conclusion}

We introduced \statebundle, a cause-centered method for constructing compact
telemetry bundles, and \benchmarkname, a cross-layer, simulator-backed
benchmark for data-center operations. Across ten agent systems,
\statebundle reduces cumulative model-token usage and improves observed overall success. The gains vary by task. In particular, agents can identify the fault mechanism yet misattribute its origin to a component affected by propagation. Preserving evidence that distinguishes these components remains a priority for future work.

%% file: sections/statements.tex
\section*{Limitations}

This work has several limitations. Its generalization to real-world
deployments remains to be
established. In addition, the training of \statebundle relies on simulator-derived root-cause and propagation labels, while a finite evidence budget may omit operationally
relevant observations.

\subsection*{AI use statement}
Generative AI tools were used to assist with editing the manuscript for
clarity and readability, preparing draft scientific illustrations, supporting qualitative data analysis, and
implementing and editing portions of the source code. We have not used generative AI tools for the rest of the required disclosure tasks. All AI-assisted text
and figures were manually reviewed and revised by the authors before
inclusion in the final manuscript. AI-assisted code was reviewed by two
authors and tested to verify its correctness and intended functionality.
The authors take full responsibility for the final manuscript, scientific
claims, figures, and software artifacts produced with the assistance of generative AI.


%% file: appendix/supplementary.tex
\section{Telemetry Canonicalization}
\label{app:canonicalization}
In \benchmarkname, causally available telemetry is first converted into
canonical observations to normalize heterogeneous telemetry across channels.
Canonical observations serve as the common input representation for all
experimental configurations evaluated in this paper.

Let
$\mathcal C=\{\mathrm{log},\mathrm{metric},\mathrm{alert},
\mathrm{trace},\mathrm{config}\}$.
At query time $t_q$, a deterministic channel adapter $A_c$ converts the causally
available observable history $R_{I,c}$ of channel $c$ into canonical observations:
\begin{equation}
    \begin{aligned}
    \mathcal O_I(t_q)
    &=
    \bigcup_{c\in\mathcal C} A_c(R_{I,c},t_q),
    \\
    o_{I,i}
    &=
    \left(
        \operatorname{id}_{I,i},
        c_{I,i},
        w_{I,i},
        p_{I,i},
        \rho_{I,i}
    \right).
    \end{aligned}
\end{equation}
Here, $o_{I,i} \in \mathcal O_I(t_q)$ denotes an individual canonical observation in the collection $\mathcal O_I(t_q)$; $\operatorname{id}_{I,i}$ is its stable identifier; $w_{I,i}$ is the closed event interval; $p_{I,i}$ is the channel-specific payload; and $\rho_{I,i}$ contains structural metadata, including subsystem assignment, entity roles, and correlation identifiers linking related observations. They segment
logs by subsystem and normalized template, metrics by metric name and entity,
alerts by type--target firing episodes, request-flow traces by
operation--source--destination, and configurations by flattened path at each
visible state or change time.

\subsection{Adapter and boundary for each modality}
Table~\ref{tab:canonical_observation_units} summarizes the modality-specific
boundaries used to construct canonical observations and the resulting payload
for each telemetry channel. The following parts detail the channel-specific normalization
and consolidation performed by each adapter.

\begin{table*}[t]
\caption{Source-code segmentation and consolidation policies for canonical
observations. ``Window'' denotes the query lookback interval ending at $t_q$.}
\label{tab:canonical_observation_units}
\centering
\begingroup
\footnotesize
\setlength{\tabcolsep}{3pt}
\renewcommand{\arraystretch}{1.06}
\begin{tabularx}{\textwidth}{@{}l
    >{\raggedright\arraybackslash}p{0.187\textwidth}
    >{\raggedright\arraybackslash}p{0.314\textwidth}
    >{\raggedright\arraybackslash}X@{}}
\toprule
Channel & Adapter input & Observation boundary & Canonical payload \\
\midrule

Log &
Sanitized observable event records &
Events assigned to the same subsystem and sharing the same normalized
message template are consolidated within the query window. &
A template aggregate containing the normalized template, event type, count,
maximum severity, severity histogram, causal rarity, burst rate, summaries of
structured event details, and first/last offsets from the window start. \\

\addlinespace[2pt]
Metric &
Metric samples from causally available state captures &
Samples with the same metric name and entity are consolidated into one
time-series segment over the query window. &
A series segment containing the name, unit, scale, timestamps, values,
missingness mask, descriptive statistics, causal normalization reference, and
resource identifier. \\

\addlinespace[2pt]
Alert &
Safe active-alert sets from successive captures &
Successive states with the same observable alert type and target are
consolidated into one firing episode, ending at resolution or at the query
time if still active. &
A deduplicated episode containing the fingerprint, type, message, target,
firing or resolved status, severity, threshold fields, duration, and safe
details. \\

\addlinespace[2pt]
Trace &
Simulator-derived per-capture request-flow records &
Records sharing the same operation, source, and destination are consolidated
over the query window. &
A request-flow group containing the operation, endpoints, request and status
counts, retry count, latency summary, and the current critical-path flag. \\

\addlinespace[2pt]
Config. &
Nested safe configuration snapshots &
Each flattened configuration path is represented by its visible state or by
a \texttt{set}, \texttt{update}, or \texttt{remove} transition. &
A scoped path--value record containing the path, typed current and previous
values, scope, \texttt{set}/\texttt{update}/\texttt{remove}/\texttt{state}
operation, and change time. \\

\bottomrule
\end{tabularx}
\endgroup
\end{table*}

\paragraph{Log adapter.}
Before grouping, the adapter replaces numeric substrings with
\texttt{<number>} and recognized server, rack, or cooling-unit identifiers
with \texttt{<resource>}.
The template identifier is a deterministic hash of the event type and
normalized message. The subsystem is inferred from the observable event type.
Historical rarity is the reciprocal of the causally visible occurrence count
of the template, and burst rate is computed from the number of retained events
and their observed span. Variable summaries are derived only from structured
\texttt{details}: numeric fields retain count, minimum, maximum, and mean,
whereas nonnumeric fields retain counts of their most frequent rendered
values. The observation interval is the first-to-last occurrence span.

\paragraph{Metric adapter.}
For each metric--entity pair, missing cadence points are represented by
\texttt{None} values and a same-length Boolean missingness mask. The payload statistics are count, minimum, maximum, mean, median, p95,
population standard deviation, endpoint slope, and last observed value. The
normalization reference is computed from causally available samples preceding
the lookback window when they exist; otherwise, the observed values in the
current segment are used as a fallback. It records the reference median,
interquartile range, last value, sample count, and optional reference end time.

\paragraph{Alert adapter.}
The fingerprint contains only the observable alert type and target. Repeated
active snapshots therefore remain one episode rather than becoming multiple
observations. Threshold information is copied from safe detail fields whose
names contain \texttt{threshold} or \texttt{limit}; the episode duration is
the firing-to-resolution interval, or the firing-to-query interval for an
active alert.

\paragraph{Trace adapter.}
The current trace source is a request-flow abstraction rather than a full
OpenTelemetry span tree. For each running workload or tenant and simulator
capture, it constructs an operation from the workload class, a source
\texttt{tenant:<id>}, a destination \texttt{service:<workload-class>}, request
count, error count, retry count, and mean/p95 latency. Canonicalization sums the
counts and retries within each operation--source--destination group, derives
successful requests as total minus errors, averages the per-capture mean
latencies, and takes the maximum available p95. The released adapter marks each
emitted group as being on the critical path.

\paragraph{Configuration adapter.}
Flattening and differencing, rather than neural encoding, determine the
configuration observation boundary. A new path is \texttt{set}, a changed
existing path is \texttt{update}, and a disappeared path is \texttt{remove}.
Each group of same-capture changes receives an opaque revision identifier. The
adapter retains both the complete set of changes inside the query window and
the latest visible state of every path so that an unchanged but operationally
relevant setting is not lost when its last update predates the window.

\section{StateBundle Details}
\label{app:statebundle}

\subsection{Modality-Specific Encoders}
\label{app:encoders}

\paragraph{Shared encoding framework.}
All modality encoders follow a common three-branch design that combines
textual content, numeric attributes, and observable structural metadata.
The text branch lowercases and tokenizes the selected textual fields, maps
each token deterministically with BLAKE2b to a trainable vocabulary entry,
and mean-pools the resulting token embeddings. The numeric branch converts
channel-specific numerical attributes into a fixed-width feature vector and
projects it to the encoder dimension. For structured payloads, numerical
fields are summarized using simple distributional statistics such as count,
mean, dispersion, range, magnitude, and the fractions of zero and negative
values. The metadata branch represents information shared across modalities,
including the primary subsystem, entity roles, timing and availability
information, missingness, parsing confidence, and other data-quality
indicators. The text,
numeric, and metadata representations are projected to the same dimension,
summed, and layer-normalized. The metric encoder additionally includes a
temporal branch for the canonical value sequence. The resulting
channel-specific representation is subsequently projected and normalized to
obtain the shared observation embedding $\mathbf z_{I,i}$ defined in the main
paper.

\paragraph{Log encoder.}
For logs, the text branch represents the normalized message template together
with the observable event type and severity. The numeric branch captures the
frequency and temporal behavior of the template, including its occurrence
count, causal rarity, burst rate, severity distribution, numerical summaries
of structured event details, and the first and last occurrence offsets within
the observation window. Thus, the encoder represents both the semantic event
pattern and how that pattern manifests during the incident window.

\paragraph{Metric encoder.}
For metrics, the text branch represents the metric name, unit, scale, and
resource description. The numeric branch summarizes the canonical segment,
including its descriptive statistics, normalization reference, sampling
interval, missingness, and sequence length.

The metric values are additionally processed as a temporal sequence. Let
$x_t$ denote the canonical metric value at position $t$, and let $m_t\in
\{0,1\}$ indicate whether that value is observed. Let
$\mu_{\mathrm{ref}}$ and $r_{\mathrm{ref}}$ denote, respectively, the median
and interquartile range of the causal normalization reference. Each observed
value is robustly normalized as
\begin{equation}
    \widetilde{x}_t
    =
    \frac{x_t-\mu_{\mathrm{ref}}}
    {|r_{\mathrm{ref}}|+\epsilon},
\end{equation}
where $\epsilon>0$ prevents division by zero; missing positions are assigned
zero while remaining distinguishable through $m_t$. The normalized sequence
and observation mask are resampled to a fixed length and jointly processed by
a gated recurrent unit (GRU). Its final representation captures the temporal
evolution of the metric and is fused with the text, numeric, and metadata
branches.

\paragraph{Alert encoder.}
For alerts, the text branch represents the alert message, type, severity,
status, and target. The numeric branch summarizes available numerical
attributes of the canonical alert episode, including its duration,
threshold-related values, and other numeric details. The resulting
representation therefore captures both the semantic alert description and
the quantitative characteristics of the episode.

\paragraph{Trace encoder.}
For traces, the text branch represents the operation, source, destination, and
request-status information of the canonical request-flow group. The numeric
branch summarizes request and status counts, retries, latency measurements,
and the critical-path indicator. The encoder therefore represents the
behavior of an interaction between two endpoints, while the construction of
that interaction group itself remains a canonicalization responsibility.

\paragraph{Configuration encoder.}
For configurations, the text branch represents the configuration path,
current and previous values, value type, scope, and operation. The numeric
branch summarizes numerical current or previous values and timing information
when present. Consequently, the encoder captures the semantic meaning and
magnitude of a configuration state or change.

\subsection{Subsystem and Global Pooling}

\label{app:Statebundle Pooling}

Let $\mathcal O_{I,s}=\{i:a(i)=s\}$. We use masked attention pooling:
\begin{equation}
    \alpha_{I,i}^{s}
    =
    \frac{
    \exp\left(\mathbf w_s^\top\tanh(W_s\mathbf z_{I,i})\right)
    }{
    \sum_{j\in\mathcal O_{I,s}}
    \exp\left(\mathbf w_s^\top\tanh(W_s\mathbf z_{I,j})\right)
    },
\end{equation}
\begin{equation}
    \mathbf h_{I,s}
    =
    \sum_{i\in\mathcal O_{I,s}}
    \alpha_{I,i}^{s}\mathbf z_{I,i}.
\end{equation}
Global pooling is analogous:
\begin{equation}
    \mathbf g_I
    =
    \sum_{s\in\mathcal S_I}
    \beta_{I,s}\mathbf h_{I,s}.
\end{equation}
Observation dropout is applied during training to reduce self-retrieval bias.

\section{Complete Training Objectives}
\label{app:losses}

\subsection{Cross-Modal Alignment}
\label{sec:cross_modal_alignment}
For each symptom vector $\mathbf v_{I,i}$, we compute a normalized
representation
\begin{equation}
    \overline{\mathbf v}_{I,i}
    =
    \frac{
        \mathbf v_{I,i}
    }{
        \left\|
        \mathbf v_{I,i}
        \right\|_2
    }.
\end{equation}

Strong positive pairs include observations from different telemetry
channels that describe a compatible local symptom for the same entity and
overlapping time interval. Observations linked by the same trace, alert
episode, deployment, configuration change, or other observable correlation
identifier are also treated as strong positives when they describe the same
local manifestation. Observations from adjacent windows are positive only
when they belong to the same continuous anomaly or alert episode.

Topology adjacency or common incident membership alone is insufficient to
define a positive pair. Observations from different stages of the same
symptom-propagation chain may describe complementary evidence and are
therefore treated as neutral unless they can be verified to represent the
same local manifestation. Uncertain pairs are also masked as neutral rather
than being forced into either the positive or negative set.

For anchor $i$, let $\mathcal P_i$ denote its positive set,
$w_{ip}$ the confidence of positive pair $(i,p)$, and $\gamma_{ia}$ the
contrast weight of candidate $a$. We use a weighted multi-positive
supervised contrastive objective \citep{khosla2020supervised}:
\begin{equation}
\begin{split}
    &\mathcal L_{\mathrm{align}}
    =
    -\frac{1}{N}
    \sum_i
    \frac{1}{
        \sum_{p\in\mathcal P_i}w_{ip}
    }
    \sum_{p\in\mathcal P_i}
    w_{ip}
    \\ &\qquad
    \log
    \frac{
        \exp
        \left(
            \operatorname{sim}
            \left(
                \overline{\mathbf v}_{i},
                \overline{\mathbf v}_{p}
            \right)/\tau
        \right)
    }{
        \sum_{a\neq i}
        \gamma_{ia}
        \exp
        \left(
            \operatorname{sim}
            \left(
                \overline{\mathbf v}_{i},
                \overline{\mathbf v}_{a}
            \right)/\tau
        \right)
    }.
\end{split}
\end{equation}

Regular candidates receive $\gamma_{ia}=1$, verified hard negatives receive
$\gamma_{ia}>1$, and possible false negatives or otherwise ambiguous pairs
receive $\gamma_{ia}=0$. The rules for building positive, neutral, and negative pairs are:

\noindent\textbf{Positive pairs} include:
\begin{itemize}
\item observations from different telemetry channels that describe a compatible local symptom for the same entity and overlapping time interval;
\item observations linked by the same trace, alert episode, deployment, configuration change, or other observable correlation identifier, when they describe the same local manifestation;
\item observations from adjacent windows when they belong to the same continuous anomaly or alert episode.
\end{itemize}
Topology adjacency or common incident membership alone is insufficient to define a positive pair.

\noindent\textbf{Neutral pairs} include:
\begin{itemize}
\item observations from different stages of the same symptom-propagation chain that provide complementary evidence but cannot be verified to represent the same local manifestation;
\item pairs whose relationship cannot be determined with sufficient confidence;
\item possible false negatives that should not be forced into either the positive or negative set.
\end{itemize}

\noindent\textbf{Hard negative pairs} include only observations whose local manifestations are confidently incompatible:
\begin{itemize}
\item observations describing clearly different symptom families, such as packet loss versus thermal overload;
\item the metric or alert with same signal name but in incompatible states, such as anomaly onset versus recovery or firing versus resolved;
\item the same log template with variable distributions indicating different operational states;
\item the same metric name with incompatible temporal behavior, such as a sudden anomaly versus normal seasonal variation; 
\item observations from the same entity or time interval that are verified to describe different local manifestations.
\end{itemize}

\subsection{Root-Cause Alignment}
\label{app:Root-Cause Alignment}

Let $d_y^{\mathrm{rc}}$ be a textual or structured description of root-cause
class $y$ and
\begin{equation}
    \mathbf e_y^{\mathrm{rc}}
    =
    \Norm\left(E_{\mathrm{rc}}(d_y^{\mathrm{rc}})\right).
\end{equation}
where $E_{\mathrm{rc}}$ denote the root-cause description encoder
that maps $d_y^{\mathrm{rc}}$ into the same root-cause relevance space as
$\mathbf g_I^{\mathrm{rel}}$.
The global loss is
{\small
\begin{equation}
\begin{split}
    \mathcal L_{\mathrm{rc}}
    =
    -\sum_I
    \log
    \frac{
    \exp\left(
    \simf(\mathbf g_I^{\mathrm{rel}},
          \mathbf e_{y_I^{\mathrm{rc}}}^{\mathrm{rc}})
    /\tau_{\mathrm{rc}}\right)
    }{
    \sum_{y\in\mathcal Y_{\mathrm{rc}}}
    \exp\left(
    \simf(\mathbf g_I^{\mathrm{rel}},
          \mathbf e_y^{\mathrm{rc}})
    /\tau_{\mathrm{rc}}\right)
    } .
\end{split}
\end{equation}
}

where $\mathcal Y_{\mathrm{rc}}$ denotes the set of root-cause classes considered during training, $y_I^{\mathrm{rc}}\in\mathcal Y_{\mathrm{rc}}$ is the ground-truth root-cause class for incident $I$.

\subsection{Propagation Supervision}
\label{app:popagation supervision}
The propagation head is
\begin{equation}
    \widehat m_{I,s}
    =
    \sigma\left(
    g_{\mathrm{prop}}
    \left[
    \mathbf h_{I,s}\Vert\mathbf g_I
    \Vert(\mathbf h_{I,s}\odot\mathbf g_I)
    \right]
    \right).
\end{equation}
With class weights $w_+$ and $w_-$,
\begin{equation}
\begin{split}
    &\mathcal L_{\mathrm{prop}}
    =
    -\sum_{I,s}
    \big[
    w_+m_{I,s}\log\widehat m_{I,s}\\
    &\qquad{}+w_-(1-m_{I,s})\log(1-\widehat m_{I,s})
    \big].
\end{split}
\end{equation}
where $m_{I,s}\in\{0,1\}$ denote the ground-truth propagation-membership label

\subsection{Latent Observation Relevance}
\label{app:Latent Observation Relevance}
We project each subsystem representation into the relevance space as
\begin{equation}
\mathbf h_{I,s}^{\mathrm{rel}}
=
\Norm(P_{\mathrm{sub}}\mathbf h_{I,s}),
\end{equation}
and define the observation relevance score as
\begin{equation}
\begin{split}
q_{I,i}
={}&
\lambda_g
\simf(
\mathbf u_{I,i},
\mathbf g_I^{\mathrm{rel}}
)
\\ &+
\lambda_s
\simf(
\mathbf u_{I,i},
\mathbf h_{I,a(i)}^{\mathrm{rel}}
)
+
\lambda_p
\widehat m_{I,a(i)}.
\end{split}
\end{equation}
The three terms respectively capture incident-level relevance, subsystem-level relevance, and the predicted propagation membership of the subsystem containing observation $i$.

\begin{table}[t]
\centering
\footnotesize
\caption{
Trainable and frozen modules during Stage 3 of
\statebundle training.
}
\label{tab:stage3_freeze}

\setlength{\tabcolsep}{2.3pt}
\begin{tabularx}{\columnwidth}{@{}>{\raggedright\arraybackslash}Xcc@{}}
\toprule
\textbf{Module}
& \textbf{Symbol}
& \textbf{Stage 3 Status} \\
\midrule

Observation relevance projection
& $P_{\mathrm{rel}}$
& Trainable \\

\addlinespace[2pt]
Subsystem relevance projection
& $P_{\mathrm{sub}}$
& Trainable \\

\addlinespace[2pt]
Modality-specific observation encoders
and channel projections
& $f_c$, $P_c$
& Frozen \\

\addlinespace[2pt]
Aspect projection
& $P_{\mathrm{asp}}$
& Frozen \\

\addlinespace[2pt]
Subsystem attention-pooling projection
& $\mathbf{W}_s$
& Frozen \\

\addlinespace[2pt]
Global relevance projection
& $P_g$
& Frozen \\

\bottomrule
\end{tabularx}
\end{table}

At the beginning of this stage, the observation and subsystem relevance projections $P_{\mathrm{rel}}$ and $P_{\mathrm{sub}}$ have not yet received direct relevance supervision. We therefore initialize both from the global relevance projection learned in Stage~2,
\begin{equation}
P_{\mathrm{rel}} \leftarrow P_g,
\qquad
P_{\mathrm{sub}} \leftarrow P_g.
\end{equation}
Accordingly, before Stage~3 optimization, the relevance score is initialized as
{\fontsize{10}{13.6}\selectfont
\begin{equation}
\begin{split}
&q_{I,i}^{(0)}
=
\lambda_g
\simf\left(
    \Norm(P_g\mathbf z_{I,i}),
    \Norm(P_g\mathbf g_I)
\right)
\\
&\quad{}+
\lambda_s
\simf\left(
    \Norm(P_g\mathbf z_{I,i}),
    \Norm(P_g\mathbf h_{I,a(i)})
\right)
\\ &\quad{}+
\lambda_p
\widehat m_{I,a(i)}.
\end{split}
\end{equation}
}

The trainable and frozen modules during Stage~3 are summarized in Table~\ref{tab:stage3_freeze}.
This initialization places observation-, subsystem-, and incident-level representations in the root-cause relevance space learned during Stage~2, avoiding an arbitrary initial selector. Throughout Stage~3, $P_g$ is frozen, while $P_{\mathrm{rel}}$ and $P_{\mathrm{sub}}$ remain trainable.

Then we use a soft inclusion gate and a normalized pooling weight to select the root-cause-related observation embeddings
\begin{equation}
    \pi_{I,i}
    =
    \sigma
    \left(
        \frac{
            q_{I,i}-\tau_{\mathrm{rel}}
        }{
            T_{\mathrm{gate}}
        }
    \right),
\end{equation}
\begin{equation}
    \alpha_{I,i}
    =
    \frac{
        \pi_{I,i}
        \exp(q_{I,i}/T_{\mathrm{rel}})
    }{
        \sum_{j=1}^{N_I}
        \pi_{I,j}
        \exp(q_{I,j}/T_{\mathrm{rel}})
        +
        \epsilon
    }.
\end{equation}

The positive observation-alignment loss is
\begin{equation}
\begin{split}
    \mathcal L_{\mathrm{obs}}^{+}
    =
    \sum_{I,i}
    \sg(\alpha_{I,i})
    \left[
    1-\simf\left(
    \mathbf u_{I,i},
    \sg(\mathbf g_I^{\mathrm{rel}})
    \right)
    \right].
\end{split}
\end{equation}
For negative incidents
$\mathcal N_I=\{J:y_J^{\mathrm{rc}}\neq y_I^{\mathrm{rc}}\}$,
\begin{equation}
\begin{split}
    &\mathcal L_{\mathrm{obs}}^{-}
    =
    \sum_{I,i}
    \sg(\alpha_{I,i})
    \frac{1}{|\mathcal N_I|}
    \\ &\qquad
    \sum_{J\in\mathcal N_I}
    \left[
    \simf(\mathbf u_{I,i},\mathbf g_J^{\mathrm{rel}})
    -\mu_{\mathrm{neg}}
    \right]_+ .
\end{split}
\end{equation}
Then
\begin{equation}
    \mathcal L_{\mathrm{obs}}
    =
    \mathcal L_{\mathrm{obs}}^{+}
    +
    \lambda_{\mathrm{neg}}\mathcal L_{\mathrm{obs}}^{-}.
\end{equation}

\subsection{Sufficiency and Comprehensiveness}
\label{app:Sufficiency and Comprehensiveness}
Using the same hierarchy as the full model,
\begin{equation}
    \mathbf g_I^{\mathrm{sel}}
    =
    \HierPool\left(
    \{\pi_{I,i}\mathbf z_{I,i}\}_{i=1}^{N_I}
    \right),
\end{equation}
\begin{equation}
    \mathbf g_I^{\mathrm{rem}}
    =
    \HierPool\left(
    \{(1-\pi_{I,i})\mathbf z_{I,i}\}_{i=1}^{N_I}
    \right).
\end{equation}

Here,
$\mathbf g_I^{\mathrm{sel}}$ is the incident representation constructed by
emphasizing observations according to their soft inclusion gates
$\pi_{I,i}$, whereas $\mathbf g_I^{\mathrm{rem}}$ is the complementary
representation obtained by weighting each observation with
$1-\pi_{I,i}$.

To evaluate whether these representations preserve the root-cause
information, we use the same root-cause prototype space introduced in the
root-cause alignment objective. For
$x\in{\mathrm{full},\mathrm{sel},\mathrm{rem}}$, we first project the
corresponding global representation into the root-cause relevance space:
\begin{equation}
\mathbf g_I^{x,\mathrm{rel}}
=
\Norm
\left(
P_{\mathrm{g}}
\mathbf g_I^{x}
\right).
\end{equation}
The root-cause score for class $y\in\mathcal Y_{\mathrm{rc}}$ is
\begin{equation}
s_I^{x}(y)
=
\frac{
\simf
\left(
\mathbf g_I^{x,\mathrm{rel}},
\mathbf e_y^{\mathrm{rc}}
\right)
}{
\tau_{\mathrm{rc}}
},
\end{equation}
where $\mathbf e_y^{\mathrm{rc}}$ is the prototype of root-cause class $y$
and $\tau_{\mathrm{rc}}>0$ is the temperature parameter. The corresponding
root-cause probability distribution is
\begin{equation}
p_I^{x}(y)
=
\frac{
\exp\left(s_I^{x}(y)\right)
}{
\sum_{y'\in\mathcal Y_{\mathrm{rc}}}
\exp\left(s_I^{x}(y')\right)
}.
\end{equation}
We denote the complete distributions by
$\mathbf p_I^{\mathrm{full}}$,
$\mathbf p_I^{\mathrm{sel}}$, and
$\mathbf p_I^{\mathrm{rem}}$.

\paragraph{Sufficiency.}
The selected observations should retain the root-cause information available
in the complete telemetry. We therefore minimize the divergence between the
root-cause distribution predicted from the full incident and that predicted
from the selected observations:
\begin{equation}
\mathcal L_{\mathrm{suf}}
=
\sum_I
D_{\mathrm{KL}}
\left(
\sg
\left(
\mathbf p_I^{\mathrm{full}}
\right)
\Vert
\mathbf p_I^{\mathrm{sel}}
\right),
\end{equation}

\paragraph{Comprehensiveness.}
Sufficiency alone is not enough because a selected subset could reproduce
the full prediction while containing observations that are not essential.
We therefore additionally require the correct-root-cause confidence to
decrease when the selected evidence is suppressed by the complementary
weights $1-\pi_{I,i}$. Let
$y_I^{\mathrm{rc}}$ denote the ground-truth root-cause class of incident
$I$. We define
\begin{equation}
\begin{split}
&\mathcal L_{\mathrm{comp}}
=
\sum_I
\Bigl[
m_{\mathrm{comp}}
-
\log
p_I^{\mathrm{full}}
\left(
y_I^{\mathrm{rc}}
\right)
\\ &\qquad{}+
\log
p_I^{\mathrm{rem}}
\left(
y_I^{\mathrm{rc}}
\right)
\Bigr]+ ,
\end{split}
\end{equation}
where $[x]+=\max(0,x)$ and $m_{\mathrm{comp}}>0$ is a margin
hyperparameter specifying the minimum desired decrease in
correct-root-cause log-confidence after the selected evidence is removed.

\subsection{Diversity}
\label{app:Diversity}
The soft anchor-diversity loss is
{\fontsize{10}{13.6}\selectfont
\begin{equation}
\begin{split}
    \mathcal L_{\mathrm{div}}
    =
    \sum_I
    \frac{
        \begin{aligned}
        &\sum_{i<j}
        \alpha_{I,i}\alpha_{I,j}
        \\ &\;
        \left[
            \simf\left(
                \sg(\mathbf v_{I,i}),
                \sg(\mathbf v_{I,j})
            \right)
            -
            \delta_{\mathrm{div}}
        \right]_+
        \end{aligned}
    }{
        \sum_{i<j}
        \alpha_{I,i}\alpha_{I,j}
        +
        \epsilon
    } .
\end{split}
\end{equation}
}
In this stage, the aspect projection $P_{\mathrm{asp}}$ is frozen, and the gradients flow only through the selection weights
$\alpha_{I,i}$, encouraging the relevance selector not to allocate large weights to multiple redundant observations.

\providecommand{\chain}{\ensuremath{\rightarrow}\ }

\begin{table*}[!tp]
\centering
\caption{Fault mechanisms and principal implemented propagation paths in
the \benchmarkname. Arrows indicate modeled dependencies;
semicolons separate additional or parallel effects.}
\label{tab:fault-propagation}
\footnotesize
\setlength{\tabcolsep}{4pt}
\begin{tabularx}{\textwidth}{
@{}r
>{\raggedright\arraybackslash}p{0.20\textwidth}
>{\raggedright\arraybackslash}X
@{}
}
\toprule
No. & Problem name & Implemented effects and propagation \\
\midrule

1 & Cooling degradation &
Reduced cooling-unit capacity and an additional global thermal offset
\chain rack and server temperatures
\chain physical-temperature-driven thermal throttling and CPU-frequency reduction
\chain compute service capacity
\chain workload queue and latency;
temperatures also affect thermal status and facility SLA. \\
\addlinespace[4pt]

2 & Rack hotspot &
Rack-specific thermal offset
\chain rack and server temperatures
\chain physical-temperature-driven thermal throttling and CPU-frequency reduction
\chain compute service capacity
\chain workload queue and latency;
temperatures also affect thermal status and facility SLA. \\
\addlinespace[4pt]

3 & Power overload &
Increased healthy-server CPU utilization and additional power draw
\chain rack power and temperatures
\chain physical thermal derating
\chain compute service capacity and workload queue/latency;
power/thermal status and facility SLA are also affected;
facility power and PUE are recomputed;
a separate direct workload latency penalty is added. \\
\addlinespace[4pt]

4 & Server failure &
Server unavailability
\chain effective workload allocation and compute capacity
\chain workload queue and latency;
failed servers consume no power, affecting rack thermal state;
failure-ratio SLA checks and a direct workload latency penalty also apply. \\
\addlinespace[4pt]

5 & Network partition &
Rack-scoped reachability loss
\chain attenuation or removal of effective server-allocation weights
\chain compute service capacity
\chain workload queue and latency. \\
\addlinespace[4pt]

6 & Storage I/O saturation &
Reduced effective storage IOPS capacity
\chain storage utilization
\chain storage latency penalty
\chain application response latency. \\
\addlinespace[4pt]

7 & Control-plane degradation &
Reduced service-capacity multiplier
\chain workload compute capacity
\chain queue and response latency;
scheduler/API latency and pending-operation metrics are also affected,
and a separate direct workload latency penalty is added. \\
\addlinespace[4pt]

8 & Application error &
Application/tenant-scoped error injection
\chain request-error rate
\chain dropped requests and facility SLA;
a separate direct application latency penalty is added. \\
\addlinespace[4pt]

9 & Thermal sensor miscalibration &
Rack/server sensor bias
\chain reported temperatures and sensor disagreement;
reported rack inlet temperature also drives thermal status
and facility SLA. \\
\addlinespace[4pt]

10 & Power budget violation &
Rack operating power budget derived from power draw at fault injection
and held fixed
\chain power-budget utilization and violation status
\chain power-budget alerts and facility SLA. \\
\addlinespace[4pt]

11 & Intermittent server failure &
Periodic server unavailability and health flapping
\chain effective workload allocation and compute capacity
\chain workload queue and latency;
server power, rack thermal state, and facility SLA checks
are also affected. \\
\addlinespace[4pt]

12 & Thermal throttling &
Direct reduction of server thermal-throttle factor and CPU-frequency scale;
a parallel rack thermal offset raises temperatures and can additionally
derate healthy servers in that rack.
The stricter direct or physical thermal limit
\chain compute service capacity
\chain workload queue and latency;
temperatures also affect thermal status and facility SLA. \\
\addlinespace[4pt]

13 & Network congestion burst &
During an active workload burst, reduced effective network-path capacity
\chain network congestion ratio
\chain network latency penalty
\chain application response latency. \\
\addlinespace[4pt]

14 & ToR packet loss &
Rack-path degradation produces loss, retransmission, and network-error
metrics; affected workload share scales the corresponding workload
metrics and latency penalty.
The penalty contributes to application latency;
workload network errors affect facility SLA. \\
\addlinespace[4pt]

15 & Autoscaler misconfiguration &
Misconfigured autoscaler policy
\chain effective server-count limit, bounded by healthy-server count
\chain workload allocation and compute capacity
\chain workload queue and latency. \\
\addlinespace[4pt]

16 & Monitoring pipeline failure &
Monitoring-pipeline degradation
\chain telemetry lag, stale update timestamps, missing-data ratios,
and pipeline status
\chain monitoring-health alerts. \\
\addlinespace[4pt]

17 & Placement policy misconfiguration &
Rack-concentrating placement policy and reduced server-count limit
\chain workload allocation and compute capacity
\chain workload queue and latency;
allocation also affects server utilization
\chain rack power and temperatures
\chain physical thermal derating and further compute-capacity reduction
when the thermal threshold is exceeded. \\
\addlinespace[4pt]

18 & Load-balancer misconfiguration &
Skewed backend weights and unhealthy-backend routing
\chain effective allocation, compute capacity, and request-error rate;
capacity affects queue and latency,
while request errors produce dropped requests and affect facility SLA. \\

\bottomrule
\end{tabularx}
\end{table*}

\section{Coupled Benchmark Specification}
\label{app:benchmark-specification}
\subsection{Details of the fault mechanisms}
The benchmark contains 18 fault mechanisms spanning facility, compute, storage,
network, control-plane, observability, and application layers. Each mechanism is
implemented with explicit cross-layer effects, allowing faults to propagate from
their source subsystem to downstream operational states and service performance.
Table~\ref{tab:fault-propagation} summarizes these mechanisms and their
principal affected-layer chains in the simulator.

\subsection{Scenario Configuration and Episode Lifecycle}
\label{app:scenario_protocol}

Each task is instantiated from a scenario manifest specifying the random seed,
configuration overrides, workload, fault mechanism and target, fault severity
and duration, permitted actions, and evaluation requirements.
Table~\ref{tab:simulator_configuration} summarizes the base simulator
configuration and shared settings of the released 72-task manifest.
Configuration overrides take precedence over the base parameters. The
released scenarios use web-service and network-heavy workloads with workload
noise disabled; demand profiles and placement settings are scenario-specific.

\begin{table}[!htbp]
\centering
\footnotesize
\caption{Base simulator parameters and shared episode settings in the
released scenario manifest.}
\label{tab:simulator_configuration}
\setlength{\tabcolsep}{3pt}
\begin{tabularx}{\columnwidth}{
@{}>{\raggedright\arraybackslash}p{.46\columnwidth}
>{\raggedright\arraybackslash}X@{}
}
\toprule
Parameter & Value \\
\midrule
Base topology & 1 room, 2 rows, 8 racks, 80 servers \\
\addlinespace[2pt]
Cooling units & 2 units, each with 50~kW baseline capacity \\
\addlinespace[2pt]
Ambient temperature & $22\,^{\circ}\mathrm C$ \\
\addlinespace[2pt]
Rack power limit / operating budget & 8~kW / 4~kW \\
\addlinespace[2pt]
Rack warning / critical temperature
& $27\,^{\circ}\mathrm C$ / $32\,^{\circ}\mathrm C$ \\
\addlinespace[2pt]
Simulator tick / automatic advancement & 1~s / disabled \\
\addlinespace[2pt]
Pre-injection stabilization & 5 ticks \\
\addlinespace[2pt]
Injected-fault duration & 1,800~simulated seconds \\
\bottomrule
\end{tabularx}
\end{table}

An episode resets the environment with the scenario seed and configuration,
starts the prescribed workload, and advances through the stabilization period.
The evaluator then privately injects one fault and applies any scenario-defined
post-injection settling ticks before exposing the resulting observations.
Fault type, target, and propagation annotations remain separate from
agent-visible telemetry. Fault expiry is governed by simulator time rather
than the wall-clock time consumed by model inference.

\subsection{Coupled State Transitions}
\label{app:coupled_dynamics}

\paragraph{Allocation, power, and temperature.}
Workload placement determines the participating servers and their utilization,
subject to server health, placement restrictions, autoscaler limits, routing,
and network reachability. Healthy-server power combines idle power with
CPU- and GPU-utilization-dependent contributions; failed servers consume no
power, whereas servers in maintenance consume half the idle power. Rack power
is the sum of its server contributions. Physical rack inlet temperature
combines ambient temperature, a linear rack-power heat term, a cooling term
proportional to the positive surplus of available cooling over total IT power,
and any global or rack-specific fault offsets. Changes in workload allocation
therefore affect both electrical and thermal state.

\paragraph{Thermal feedback to compute.}
For physical rack inlet temperature $T$, the simulator applies the
compute-capacity factor
\begin{equation}
    \begin{split}
    &\eta(T)
    =
    \max\!\biggl\{
        0.2,\\
    &\quad
        1-0.5\max\!\left(0,
        \frac{T-T_{\mathrm{warn}}}
             {T_{\mathrm{crit}}-T_{\mathrm{warn}}}
        \right)
    \biggr\},
    \end{split}
\end{equation}
where $\eta(T)$ is the physical thermal-derating factor and
$T_{\mathrm{warn}}$ and $T_{\mathrm{crit}}$ are the configured warning and
critical temperatures. The factor is 1 at or below the warning threshold,
0.5 at the critical threshold, and bounded below by 0.2. For a healthy
server, this physical limit is combined with any directly injected
thermal-throttling limit by taking the smaller factor; CPU-frequency scale
follows the resulting factor. Placement, power, temperature, and thermal
factors are resolved through a bounded iterative recalculation without
advancing simulator time or repeatedly accumulating queue demand.
Sensor bias changes reported temperatures and thermal status, but not the
physical temperature used for compute derating. This thermal relation is a
deterministic simulator approximation rather than a calibrated hardware model.

\paragraph{Capacity, queueing, and service performance.}
Effective service capacity depends on eligible compute resources, their
thermal factors, workload resource requirements, and control-plane and routing
modifiers. For an active single workload with eligible servers, let $Q_t$ be
the existing queue length, $D_t$ and $C_t$ the demand and service-capacity rates
used for an update, and $\Delta t$ the elapsed simulator time. Backlog evolves as
\begin{equation}
    Q_{t+\Delta t}
    =
    \max\!\left\{0,
        \operatorname{round}\!\left(
            Q_t+(D_t-C_t)\Delta t
        \right)
    \right\},
\end{equation}
where $\operatorname{round}$ converts the result to an integer request count.
A capacity reduction produces backlog only when demand exceeds the
remaining capacity; existing backlog drains when capacity exceeds demand.
Network congestion and storage utilization are demand-to-effective-capacity
ratios that contribute separate latency penalties. In particular, storage
utilization denotes I/O-capacity pressure, not occupied disk space, and can
increase under unchanged I/O demand when storage throughput capacity falls.
Queueing, service time, network and storage penalties, and fault-specific
penalties jointly determine application latency.

\subsection{Agent Interface and Operational Health}
\label{app:interface_health}

\paragraph{Permitted interactions.}
Evidence-supported fault identification (ESFI), localization, and RCA permit observation and explicit time
advancement, whereas mitigation additionally exposes a scenario-specific
subset of controls. Control families include cooling adjustment, workload
migration and throttling, server maintenance, sensor calibration, autoscaler
and placement-policy updates, monitoring repair, and load-balancer
reconfiguration. Requests are checked against the action interface and the
task's permitted operations. Observation alone does not advance time;
time-advancement operations execute the requested ticks, and a control may be
followed by a specified number of ticks before updated telemetry is returned.
The agent receives observable telemetry rather than evaluator-owned fault
annotations or scoring state.

\paragraph{Control semantics.}
Partial placement-policy updates modify supplied fields while preserving
omitted fields. Thus, changing a placement strategy does not automatically
remove an existing server-count cap. Workload migration moves a fraction of
the source rack's current configured allocation, not a fraction of its original
allocation; the source must contain allocated workload and the destination
must have healthy servers. Consequently, repeated fractional migrations need
not fully evacuate a rack, and a successful control invocation does not itself
establish recovery.

\paragraph{Aggregate health.}
The facility SLA is a simulator-wide binary status, marked violated if any
rack has critical reported thermal status, exceeds its power limit or operating
power budget, or if the failed-server fraction, workload queue, network-error
rate, or application-error rate violates its corresponding condition.
The default thresholds are a failed-server fraction above 5\%, a queue above
1,000 requests, and any positive network- or application-error rate.
Latency, network congestion, and thermal-throttle factors are not direct
predicates of this aggregate status.
  
\subsection{Task-Specific Evaluation Criteria}
\label{app:benchmark}
\paragraph{ESFI.}
A ESFI episode is considered successful only if:
\begin{itemize}
    \item the agent affirmatively identifies an incident;
    \item the agent correctly specifies the underlying fault mechanism; and
    \item the agent provides at least one supporting evidence term that appears in its observation history.
\end{itemize}

\paragraph{Localization.}
A localization task is successful if the agent identifies the correct faulty component or operational scope. The submitted target must match an identifier or accepted alias defined for the scenario.

\paragraph{Root-cause analysis (RCA).}
To evaluate RCA, we require the agent to identify not only the underlying fault mechanism, but also where the fault occurs, the operational domain to which it belongs, and the evidence supporting the diagnosis. Concretely, an RCA episode is successful only if:
\begin{itemize}
    \item the agent correctly identifies the underlying fault mechanism;
    \item the agent correctly identifies the faulty component;
    \item the agent correctly identifies the operational domain; and
    \item the agent provides at least one supporting evidence term that appears in its observation history.
\end{itemize}

\paragraph{Mitigation.}
A mitigation task is successful if the agent performs all required control actions before the injected fault expires and restores the system to a healthy state. After the mitigation actions, the evaluator checks the system for ten consecutive simulator ticks. During this period, all scenario-specific health requirements must remain satisfied. The evaluator uses privileged simulator state for this verification.

Because deterministic term matching cannot enumerate all semantically valid ways in which an agent may express a correct diagnosis, we use an LLM-based
semantic judge for ESFI, localization, and RCA tasks. Specifically, in our experiments, GPT-6 Astra with medium reasoning effort evaluates each required component of the agent submission against the scenario ground truth, accounting for semantically equivalent descriptions rather than requiring an exact lexical match. This procedure reduces false negatives caused by differences in wording or output structure while preserving the task-specific correctness criteria defined above.

\subsection{Evaluation of the LLM-based semantic judge}
To assess the reliability of the LLM-based semantic judge, we audit
54 agent submissions covering all 18 fault mechanisms and the three diagnostic
objectives (ESFI, localization, and RCA). The submissions are randomly
sampled from the complete set of agent outputs, with one response selected for
each fault-mechanism--objective combination. Two reviewers independently
evaluate each submission against the applicable task-specific criteria using
the submitted answer, scenario ground truth, and agent-visible observation
history. Disagreements are resolved through adjudication to establish the
human reference.

We compare the deployed LLM semantic judge with a deterministic matcher based
on a human-reviewed, field-specific alias library constructed independently of
the audited responses. Both evaluators assess the same submissions under the
same task-specific criteria, with a response considered successful only when
all applicable requirements are satisfied. We report agreement with the human
reference together with false-acceptance and false-rejection rates. To assess
stability, the LLM judge is run independently three times on each submission.

As shown in Table~\ref{tab:semantic_matcher_audit}, the LLM semantic judge
achieves 100\% agreement with the adjudicated human reference across the
audited submissions. In comparison, the lexicon-based matcher achieves
87.04\% agreement and exhibits a 15.91\% false-rejection rate, indicating that
exact or alias-based matching can reject semantically correct responses that
are expressed differently from the predefined lexical forms.
\begin{table}[!tbp]
\centering
\footnotesize
\caption{
Human-reference audit of the diagnostic evaluators. FPR and FNR denote false-acceptance and false-rejection rates, respectively.
}
\label{tab:semantic_matcher_audit}

\setlength{\tabcolsep}{4pt}
\begin{tabular*}{\columnwidth}{@{\extracolsep{\fill}}lccc@{}}
\toprule
Evaluator

& Correct Rate$\uparrow$
& FPR $\downarrow$
& FNR $\downarrow$ \\
\midrule

Lexicon-based matcher
& 87.04\%
& 0
& 15.91\% \\

LLM semantic judge
& 100\%
& 0
& 0 \\

\bottomrule
\end{tabular*}

\end{table}

\section{Extended Experimental Design}
\label{app:experiments}

\providecommand{\tbd}{\textemdash}

\subsection{Dataset Generation}
\label{app:dataset_generation}

\paragraph{Episode generation.}
We generate the \statebundle training dataset using the cross-layer simulator
with a deterministic sampler over fault mechanisms and targets, topologies,
workloads, fault severities, and injection timing. Each episode comprises
baseline, active-fault, and recovery phases. Canonical observations are stored
separately from privileged simulator-derived labels. Stage~1 constructs
training-only positive, hard-negative, and neutral cross-modal pairs, while
pair-aware batching ensures that both endpoints of each selected positive pair
appear in the same batch. When no reliable
cross-modal positive exists, two semantics-preserving views of the same
observation provide the positive pair. For Stages~2--3, we sample
$K_{\mathrm{snap}}$ temporally separated snapshots from the active-fault phase
of each episode; we set $K_{\mathrm{snap}}=4$ in all experiments. Limiting the
number of snapshots per episode prevents longer incidents from contributing
disproportionately more training examples. Table~\ref{tab:dataset_statistics}
summarizes the final dataset after quality filtering and stage-specific
preparation.

Episodes are assigned to incident-disjoint splits to construct training validation and test set before Stage-1 pair mining
and Stage-2/3 snapshot sampling. The generator excludes every seed reserved by
the agent benchmark.

\begin{table*}[!t]
\centering
\small
\caption{\statebundle dataset statistics after quality filtering and
stage-specific preparation. Pair counts are used only by Stage~1.}
\label{tab:dataset_statistics}
\begin{tabular*}{\linewidth}{@{\extracolsep{\fill}}lrrrrrr@{}}
\toprule
Split & Incidents & Snapshots & Observations & Positive & Hard neg. & Neutral \\
\midrule
Train      & 1868 & 7472 & 924946 & 100000 & 100000 & 100000 \\
Validation & 230  & 920  & 115364 & 10000  & 10000  & 10000 \\
Test       & 206  & 824  & 102945 & 10000  & 10000  & 10000 \\
\bottomrule
\end{tabular*}
\end{table*}

\providecommand{\tbd}{\textemdash}

\subsection{Agent Configurations}
\label{app:agent_configurations}

\paragraph{Controlled agents.}
The controlled agent uses one fixed system prompt, response schema, tool
wrapper, and state machine for every LLM backend. Only provider-specific API
parameters differ. The detailed model configurations are reported in Table~\ref{tab:model_configuration}. To reduce sampling variability, we set the temperature to 0 for models that support configurable temperature values. For Claude Sonnet 5, Claude Opus 5, and GPT-6 Astra, which do not support custom temperature settings, we use the provider defaults.

\paragraph{Black-box systems.}
Codex agents are evaluated as complete agent systems through an
isolated workspace containing only the benchmark tool bridge and public task
instructions. 

\begin{table*}[!t]
\centering
\footnotesize
\setlength{\tabcolsep}{3.5pt}
\caption{Model and agent-system configuration.}
\label{tab:model_configuration}

\begin{tabular*}{\linewidth}{@{\extracolsep{\fill}}lllllll@{}}
\toprule
Display name
& Provider/system
& \shortstack[l]{Reasoning\\setting}
& Temperature
& \shortstack[l]{Max\\output}
& \shortstack[l]{Context\\limit}
& \shortstack[l]{Token\\accounting} \\
\midrule

DeepSeek-V4-Flash-0731
& DeepSeek
& Thinking disabled
& 0
& 1,024
& 1,000,000
& API I/O \\

GPT-5.6 Luna
& OpenAI
& \texttt{none}
& 0
& 1,024
& 1,050,000
& API I/O \\

Gemini 3.1 Flash-Lite
& Google
& \texttt{minimal}
& 0
& 1,024
& 1,048,576
& API I/O \\

Claude Sonnet 5
& Anthropic
& \texttt{medium}
& Default
& 1,024
& 1,000,000
& API I/O \\

GPT-5.6 Sol
& OpenAI
& \texttt{medium}
& 0
& 1,024
& 1,050,000
& API I/O \\

Claude Opus 5
& Anthropic
& \texttt{medium}
& Default
& 1,024
& 1,000,000
& API I/O \\

GPT-6 Astra
& OpenAI
& \texttt{medium}
& Default
& 1,024
& 1,050,000
& API I/O \\

Codex
& OpenAI
& \texttt{none / medium}$^{a}$
& Unset
& Unset
& 1,050,000
& Codex trace I/O \\
\bottomrule
\end{tabular*}

\par\smallskip
\begin{minipage}{\textwidth}
\footnotesize

$^{a}$Codex runs backed by GPT-5.6 Luna use reasoning
\texttt{none}; runs backed by GPT-5.6 Sol and GPT-6 Astra use
reasoning \texttt{medium}.

\end{minipage}
\end{table*}

\subsection{Details for STbase}
\label{app: STbase}

To compare \statebundle with a baseline using the same training supervision as \statebundle and isolate the contribution of the hierarchical design, we construct STbase, a flat counterpart of \textsc{StateBundle} trained with the same root-cause and propagation supervision. STbase retains the observation encoder architecture and Stage~1 training
strategy of \statebundle, while following the same training and inference protocols with matched hyperparameters.

Unlike \statebundle, STbase does not construct subsystem-level representations. Instead, observation embeddings are pooled directly into an incident-level representation, propagation membership is
predicted at the observation level rather than the subsystem level, and the subsystem-level relevance term is omitted from the retrieval
score. We detail these differences in the following sections.

\paragraph{Observation representation.}
Instead of the subsystem and global pooling in Appendix~\ref{app:Statebundle Pooling}, it aggregates all $N_I$ observations of incident $I$ with a single masked attention pooling:
\begin{equation}
\begin{aligned}
\omega_{I,i}&=\frac{\exp\left(\mathbf{w}_{\mathrm{flat}}^{\top}\tanh(\mathbf{W}_{\mathrm{flat}}\mathbf{z}_{I,i})\right)}{\sum_{j=1}^{N_I}\exp\left(\mathbf{w}_{\mathrm{flat}}^{\top}\tanh(\mathbf{W}_{\mathrm{flat}}\mathbf{z}_{I,j})\right)},
\\
\mathbf{g}^{\mathrm{flat}}_{I}&=\sum_{i=1}^{N_I}\omega_{I,i}\,\mathbf{z}_{I,i},
\end{aligned}
\label{eq:sbflat-pool}
\end{equation}
where $\mathbf{w}_{\mathrm{flat}}$ and $\mathbf{W}_{\mathrm{flat}}$ are trainable pooling parameters. It has the same form as the subsystem pooling of \textsc{StateBundle} but operates over all observations of the incident rather than within each subsystem.

\paragraph{Stage 2: root-cause and propagation supervision.}
The flat incident representation is projected into the root-cause relevance space by the global relevance projection, $\mathbf{g}^{\mathrm{rel}}_{I}=\mathrm{Norm}(P_g\mathbf{g}^{\mathrm{flat}}_{I})$, and aligned with the correct root-cause prototype through the loss $\mathcal{L}_{\mathrm{rc}}$ in Appendix~\ref{app:Root-Cause Alignment}, using the same root-cause classes $\mathcal{Y}_{\mathrm{rc}}$, description encoder $E_{\mathrm{rc}}$, and temperature $\tau_{\mathrm{rc}}$ as \textsc{StateBundle}.

Since STbase forms no subsystem representations, it cannot apply the subsystem-level propagation head. We instead predict propagation membership for each observation with a head of the same form:
\begin{equation}
\widehat{m}^{\mathrm{obs}}_{I,i}=\sigma\left(g^{\mathrm{flat}}_{\mathrm{prop}}\left[\mathbf{z}_{I,i}\,\|\,\mathbf{g}^{\mathrm{flat}}_{I}\,\|\,(\mathbf{z}_{I,i}\odot\mathbf{g}^{\mathrm{flat}}_{I})\right]\right).
\label{eq:sbflat-prop-head}
\end{equation}
Each observation inherits the propagation label of the subsystem to which resource metadata assigns it, $m^{\mathrm{obs}}_{I,i}=m_{I,a(i)}$. With $\mathcal{O}_{I,s}=\{i:a(i)=s\}$, the propagation loss is
\begin{equation}
\begin{aligned}
\mathcal{L}^{\mathrm{flat}}_{\mathrm{prop}}&=-\sum_{I}\sum_{s\in\mathcal{S}_I}\frac{1}{|\mathcal{O}_{I,s}|}\sum_{i\in\mathcal{O}_{I,s}}\\
&\quad\Big[w_{+}m^{\mathrm{obs}}_{I,i}\log\widehat{m}^{\mathrm{obs}}_{I,i}\\
&\qquad+w_{-}\big(1-m^{\mathrm{obs}}_{I,i}\big)\log\big(1-\widehat{m}^{\mathrm{obs}}_{I,i}\big)\Big],
\end{aligned}
\label{eq:sbflat-lprop}
\end{equation}
where $w_{+}$ and $w_{-}$ are the class weights of $\mathcal{L}_{\mathrm{prop}}$ (Appendix~\ref{app:popagation supervision}). The normalization by $|\mathcal{O}_{I,s}|$ make sure each subsystem is assigned with the same total loss weight as in $\mathcal{L}_{\mathrm{prop}}$. The subsystem assignment $a(i)$ is used only to construct training targets; the scoring model of STbase does not group observations by subsystem at inference time. Stage~2 optimizes
\begin{equation}
\mathcal{L}^{(2)}_{\mathrm{flat}}=\lambda_{\mathrm{rc}}\mathcal{L}_{\mathrm{rc}}+\lambda_{\mathrm{prop}}\mathcal{L}^{\mathrm{flat}}_{\mathrm{prop}},
\label{eq:sbflat-stage2}
\end{equation}
\paragraph{Stage 3: evidence selection.}
Since STbase has no subsystem relevance projection, for the parameter initialization of this stage, only the observation relevance projection is initialized from the global relevance projection learned in Stage~2, $P_{\mathrm{rel}}\leftarrow P_g$, after which $P_g$ is frozen. The retrieval score becomes
\begin{equation}
q^{\mathrm{flat}}_{I,i}=\lambda_g\,\mathrm{sim}\big(\mathbf{u}_{I,i},\mathbf{g}^{\mathrm{rel}}_{I}\big)+\lambda_p\,\widehat{m}^{\mathrm{obs}}_{I,i},
\label{eq:sbflat-score}
\end{equation}

The soft inclusion gates $\pi_{I,i}$ and normalized selection weights $\alpha_{I,i}$ are computed from $q^{\mathrm{flat}}_{I,i}$ exactly as in Appendix~\ref{app:Latent Observation Relevance}. For the sufficiency and comprehensiveness objectives, the hierarchical pooling is replaced by the flat pooling in Eq.~\eqref{eq:sbflat-pool}:
\begin{equation}
\begin{aligned}
\mathbf{g}^{\mathrm{sel}}_{I}&=\mathrm{FlatPool}\big(\{\pi_{I,i}\mathbf{z}_{I,i}\}_{i=1}^{N_I}\big),
\\
\mathbf{g}^{\mathrm{rem}}_{I}&=\mathrm{FlatPool}\big(\{(1-\pi_{I,i})\mathbf{z}_{I,i}\}_{i=1}^{N_I}\big),
\end{aligned}
\label{eq:sbflat-selrem}
\end{equation}
and the full-incident distribution $p^{\mathrm{full}}_{I}$ is computed from $\mathbf{g}^{\mathrm{flat}}_{I}$. $\mathcal{L}_{\mathrm{obs}}$, $\mathcal{L}_{\mathrm{suf}}$, and $\mathcal{L}_{\mathrm{comp}}$ are same as the loss defined in Appendices~\ref{app:Latent Observation Relevance} and~\ref{app:Sufficiency and Comprehensiveness}, with all incident-level representations obtained by flat pooling, and $\mathcal{L}_{\mathrm{div}}$ is same as it in Appendix~\ref{app:Diversity} is unchanged because it depends only on the selection weights and the frozen aspect embeddings. The Stage~3 objective $\mathcal{L}^{(3)}$ and its weights $\lambda_{\mathrm{obs}}$, $\lambda_{\mathrm{suf}}$, $\lambda_{\mathrm{comp}}$, and $\lambda_{\mathrm{div}}$ are identical to those of \textsc{StateBundle}.

\subsection{Training data construction for mechanism hold-out experiment.}
\label{app:mechanism hold-out}
We hold out the thermal-derating family, which comprises the four mechanisms whose principal propagation path passes through physical thermal derating: cooling degradation, rack hotspot, power overload, and thermal throttling 

\paragraph{Training data construction.}
The training data are generated with the same simulator and deterministic sampling procedure as in the ID setting. Starting from the in-distribution training and validation splits, we remove every incident whose injected fault belongs to the held-out family. Since a smaller training set could by itself degrade performance and thereby confound the effect of mechanism novelty, we generate additional incidents from the remaining 14 mechanisms until, after quality filtering, the numbers of training and validation incidents equal those of the in-distribution setting.

The additional incidents also exclude the scenario-factor values held out for the evaluation. Their seeds are disjoint from every seed reserved by the agent benchmark. All incidents are assigned to incident-disjoint splits before Stage-1 pair mining and Stage-2/3 snapshot sampling. Stage~1 then mines the same numbers of positive, hard-negative, and neutral pairs as in the in-distribution setting, and Stages~2--3 sample $K_{\mathrm{snap}}=4$ active-fault snapshots per incident.

In the training stage the model structure and the training hyperparameters are kept identical to those used in the ID setting.

\subsection{Out-of-Distribution Generalization}
\label{app:ood}
To evaluate the generalizing capacity of \statebundle, we hold out selected factors along the workload, topology, and target axes during training. For evaluation dataset, we reconstruct the 72 benchmark problems by varying exactly one held-out factor per problem while keeping all remaining factors unchanged. This preserves maximal alignment with the original problem set and minimizes performance differences attributable to changes in evaluation instances rather than distribution shift itself. In addition, to further evaluate whether \statebundle generalizes to unseen fault mechanisms and propagation patterns, we retrain it with an entire propagation family held out. The concrete training data construction methods are described in Appendix~\ref{app:mechanism hold-out}.

We use GPT-5.6 Sol and Gemini 3.1 Flash-Lite as agent backends and compare their in-distribution (ID), factor-OOD (held-out scenario-factor values), and mechanism-OOD performance (held-out fault mechanisms). Table~\ref{tab:ood} shows that \statebundle maintains comparable performance under held-out distribution shifts. Table~\ref{tab:mechanism-holdout} further shows that the model trained without the four thermal-derating fault mechanisms achieves comparable performance to the ID-trained model on these held-out tasks. These results suggest that  \statebundle's  compact evidence representation generalizes beyond the training configurations to changes in workload, topology, fault target and mechanism.

\begin{table*}[t]
\centering
\small
\setlength{\tabcolsep}{3.5pt}
\begin{tabular*}{\textwidth}{@{\extracolsep{\fill}}llrrrrrr@{}}
\toprule
Agent & Setting & ESFI & Localize & RCA & Mitigate & Overall & Tokens \\
\midrule
\multirow{3}{*}{Gemini 3.1 Flash-Lite} & ID & 83.3 & 90.7 & 79.6 & 61.1 & 78.7 & 26{,}552 \\
 & Factor-OOD & 88.9 & 88.9 & 77.8 & 63.0 & 79.6 & 27{,}384 \\
 & Mechanism-OOD$^{*}$ & 85.2 & 87.0 & 81.5 & 57.4 & 77.8 & 26{,}298 \\
\midrule
\multirow{3}{*}{GPT-5.6 Sol} & ID & 98.1 & 92.6 & 90.7 & 68.5 & 87.5 & 77{,}388 \\
 & Factor-OOD & 92.6 & 94.4 & 90.7 & 66.7 & 86.1 & 79{,}619 \\
 & Mechanism-OOD & 94.4 & 92.6 & 87.0 & 74.1 & 87.0 & 79{,}493 \\
\bottomrule
\end{tabular*}
\caption{Success rates (\%) and mean model tokens per episode across all 72 tasks. Factor-OOD changes one scenario factor per task. Mechanism-OOD excludes the thermal-derating family from training. }
\label{tab:ood}
\end{table*}

\begin{table}[t]
\centering
\small
\setlength{\tabcolsep}{2pt}
\begin{tabular*}{\columnwidth}{@{\extracolsep{\fill}}lrrrrr@{}}
\toprule
Agent, setting & ESFI & Loc. & RCA & Mit. & All \\
\midrule
Gemini, ID & 83.3 & 91.7 & 75.0 & 50.0 & 75.0 \\
Gemini, OOD & 91.7 & 83.3 & 66.7 & 50.0 & 72.9 \\
\midrule
Sol, ID & 91.7 & 91.7 & 83.3 & 58.3 & 81.3 \\
Sol, OOD & 83.3 & 100.0 & 75.0 & 75.0 & 83.3 \\
\bottomrule
\end{tabular*}
\caption{Success rates (\%) on the four thermal-derating mechanisms with ID and mechanism-OOD training. Each agent has 12 trials per objective and 48 overall.}
\label{tab:mechanism-holdout}
\end{table}

\subsection{Sensitivity to the Telemetry Token Budget}

To assess the sensitivity of \statebundle to the telemetry token budget $B$, we evaluate $B\in\{2048,4096,8192,16384\}$ while keeping all other experimental settings fixed. We use Codex backed by GPT-5.6 Luna as the agent for this analysis. As shown in Table~\ref{tab:token_budget_sensitivity}, increasing the budget from 2048 to 4096 improves overall success from 71.8\% to 76.4\%. Further increasing the budget, however, does not lead to monotonic improvements, while token usage increases steadily as the budget grows. These results indicate that providing additional telemetry beyond a moderate budget does not necessarily improve downstream agent performance.

\begin{table*}[t]
\centering
\footnotesize
\setlength{\tabcolsep}{3pt}
\caption{
Sensitivity analysis of the \statebundle telemetry token budget $B$.
}
\label{tab:token_budget_sensitivity}

\begin{tabular*}{\linewidth}{@{\extracolsep{\fill}}lcccccc@{}}
\toprule
System
& ESFI $\uparrow$
& Localize $\uparrow$
& RCA $\uparrow$
& Mitigate $\uparrow$
& Overall $\uparrow$
& Token usage $\downarrow$ \\
\midrule

Codex (GPT-5.6 Luna, W.S., $B=2048$)
& 87.0\%
& 94.4\%
& 72.2\%
& 33.3\%
& 71.8\%
& 82{,}717 \\

Codex (GPT-5.6 Luna, W.S., $B=4096$)
& 90.7\%
& 92.6\%
& 72.2\%
& 50.0\%
& 76.4\%
& 113{,}484 \\

Codex (GPT-5.6 Luna, W.S., $B=8192$)
& 90.7\%
& 87.0\%
& 74.1\%
& 44.4\%
& 74.1\%
& 150{,}598 \\

Codex (GPT-5.6 Luna, W.S., $B=16384$)
& 83.3\%
& 90.7\%
& 77.8\%
& 50.0\%
& 75.5\%
& 174{,}291 \\

\bottomrule
\end{tabular*}
\end{table*}

\subsection{Robustness Stress Tests}
\label{app:stress tests}

To evaluate the robustness of \statebundle under challenging operating conditions, we construct additional stress-test suites covering three types of distribution shifts: stochastic system dynamics, telemetry imperfections, and concurrent fault incidents.

\paragraph{Stochastic system dynamics.}
To evaluate robustness to dynamic workload variability, we reuse the original 72 benchmark tasks and introduce temporally correlated workload fluctuations while retaining the original fault mechanisms, targets, and evaluation objectives. Let $\bar D_t$ denote the workload demand in the original deterministic scenario. The perturbed demand is defined as

\begin{equation}
D_t = \max(0,\bar D_t(1+\epsilon_t)),
\end{equation}
where $\epsilon_t$ follows a first-order autoregressive (AR(1)) process:
\begin{equation}
\epsilon_t =
\rho\epsilon_{t-1}
+
\sigma\sqrt{1-\rho^2}\xi_t,
\qquad
\xi_t\sim\mathcal{N}(0,1).
\end{equation}

We set $\rho=0.95$ and $\sigma=0.05$. The process is initialized from its stationary distribution, $\epsilon_0\sim\mathcal{N}(0,\sigma^2)$. Stochastic fluctuations are applied throughout the healthy, fault-active, and recovery phases. At each simulator tick, a single workload disturbance is sampled and propagated through the existing resource-utilization, power, thermal, and service-performance dependencies.

\paragraph{Telemetry imperfections.}

To evaluate robustness to incomplete and delayed observations, we reuse the original 72 benchmark tasks while introducing two telemetry corruption mechanisms: random observation loss and delayed telemetry delivery.

For observation loss, each eligible canonical observation is independently dropped with probability $p_{\mathrm{drop}}$. For delayed telemetry, each eligible observation is independently selected with probability $p_{\mathrm{delay}}$, and its availability timestamp is shifted by a nonnegative delay $d$. An observation generated at time $t$ therefore becomes available to the agent only at time $t+d$. In our experiments, we set $p_{\mathrm{drop}}=p_{\mathrm{delay}}=0.05$ and sample the delivery delay $d$ uniformly from the discrete interval $[1,10]$ simulator ticks.

\paragraph{Concurrent fault incidents.}
We construct a concurrent-fault evaluation suite using the 18 existing fault mechanisms. To ensure balanced coverage, we randomly permute the 18 mechanisms using a specific seed and pair each mechanism with its successor in the permutation, treating the sequence as circular. This produces 18 distinct fault pairs, with each mechanism appearing in exactly two pairs. For each pair, we inject both faults simultaneously after the pre-injection stabilization period.

For the criteria, we extend the original task evaluation criteria to accommodate multiple simultaneous root causes. Concretely, ESFI requires identifying both fault mechanisms with supporting evidence; localization requires identifying both faulty targets; and root-cause analysis requires correctly associating each mechanism with its corresponding target and supporting evidence. Mitigation succeeds only when the required corrective actions resolve both faults and restore system health throughout the stability verification window. The agent is informed that either one or two faults may be injected, but the actual number is not disclosed.

We use Codex
backed by GPT-5.6 Luna for stress tests. As shown in Table~\ref{tab:Stress Tests}, \statebundle maintains its performance advantage over Full-Canonical under stochastic system dynamics and telemetry imperfections, indicating robustness to these perturbations. Notably, both methods exhibit limited performance degradation under telemetry imperfections, which may be due to the availability of complementary evidence across telemetry channels allows agents to identify faults even when some observations are missing or delayed. Under concurrent fault incidents, the performance gap between \statebundle and Full-Canonical narrows. One possible explanation is that \statebundle is trained exclusively on single-fault incidents, which may limit its ability to preserve evidence for multiple simultaneous root causes. Nevertheless, \statebundle continues to outperform Full-Canonical in task success while consuming fewer model tokens, suggesting that its evidence-selection strategy remains beneficial under concurrent-fault conditions.

\begin{table*}[t]
\centering
\footnotesize
\setlength{\tabcolsep}{3pt}
\caption{
Robustness evaluation of Codex (GPT-5.6 Luna) with and without \statebundle under the original benchmark setting and three stress-test conditions: stochastic workload dynamics, telemetry imperfections, and concurrent fault incidents.
}
\label{tab:Stress Tests}

\begin{tabular*}{\linewidth}{@{\extracolsep{\fill}}lcccccc@{}}
\toprule
System
& ESFI $\uparrow$
& Localize $\uparrow$
& RCA $\uparrow$
& Mitigate $\uparrow$
& Overall $\uparrow$
& Token usage $\downarrow$ \\
\midrule

Codex (GPT-5.6 Luna)
& 92.6\%
& 85.2\%
& 68.5\%
& 35.2\%
& 70.4\%
& 181{,}200 \\

Codex (GPT-5.6 Luna, W.S.)
& 90.7\%
& 92.6\%
& 72.2\%
& 50.0\%
& 76.4\%
& 113{,}484 \\

\midrule
\multicolumn{7}{l}{\textit{Stochastic}} \\[2pt]

Codex (GPT-5.6 Luna)
& 88.9\% & 85.2\% & 63.0\% & 31.5\%
& 67.1\% & 233{,}323 \\

Codex (GPT-5.6 Luna, W.S.)
& 87.0\% & 90.7\% & 75.9\% & 42.6\%
& 74.1\% & 157{,}372 \\

\midrule
\multicolumn{7}{l}{\textit{Imperfect}} \\[2pt]

Codex (GPT-5.6 Luna)
& 87.0\% & 88.9\% & 64.8\% & 33.3\%
& 68.5\% & 179{,}937 \\

Codex (GPT-5.6 Luna, W.S.)
& 90.7\% & 92.6\% & 70.4\% & 51.9\%
& 76.4\% & 113{,}105 \\

\midrule
\multicolumn{7}{l}{\textit{Concurrent}} \\[2pt]

Codex (GPT-5.6 Luna)
& 81.5\% & 85.2\% & 50.0\% & 31.5\%
& 62.0\% & 402{,}993 \\

Codex (GPT-5.6 Luna, W.S.)
& 75.9\% & 87.0\% & 53.7\% & 38.9\%
& 63.9\% & 240{,}364 \\

\bottomrule
\end{tabular*}
\end{table*}

\subsection{Causal mechanisms test of \statebundle}

To examine whether \statebundle selects evidence associated with the actual fault origin rather than exhibiting fixed preferences for particular resources, we conduct a fault-target relocation experiment. The experiment evaluates whether the selected evidence anchors shift toward a newly faulted target when the fault location changes.

\paragraph{Experimental construction.}
We select ten fault mechanisms from \benchmarkname whose injected faults can be associated with a specific rack, server, or tenant. For each mechanism, we select two distinct valid targets, denoted by $A$ and $B$. We construct paired scenarios that differ only in the injected fault target, leaving the other elements such as topology, workload configuration, fault mechanism, severity, injection time fixed. 

We repeat this procedure for five trials per mechanism. To isolate evidence-selection behavior from subsequent agent decisions, we extract canonical observations at the same fixed post-injection query time in both scenarios, before any agent actions are performed.

\paragraph{Observation-to-target assignment.}
To quantify the location of selected evidence, we assign each canonical observation to its corresponding resource target using observable resource identifiers and metadata. For rack-level faults, observations associated with the rack or its constituent servers are attributed to that rack. For server- and tenant-level faults, observations are assigned according to their corresponding server or tenant identifiers. 

\paragraph{Metrics}
We use Fault-Target Anchor Share (FTAS) and Paired Target-Switch Effect (PTSE) to assess whether \statebundle
selects evidence associated with the actual fault target. FTAS  measures the proportion of selected anchors associated with
the injected fault target. Let $\mathcal{A}_I$ denote the anchor set selected for incident $I$, $T_I$ its injected fault target, and $r(i)$ the target associated with observation $i$. We define

\begin{equation}
\mathrm{FTAS}(I) =
\frac{1}{|\mathcal{A}_I|}
\sum_{i\in\mathcal{A}_I}
\mathbb{I}[r(i)=T_I].
\end{equation}

where $\mathbb{I}[\cdot]$ is the indicator function. 

FTAS alone cannot distinguish fault-responsive selection from a fixed preference for particular targets. We therefore introduce PTSE, which explicitly measures how anchor allocation changes when the injected fault moves between two targets.

For a matched pair, let $S_X^{(Y)}$ denote the proportion of selected anchors associated with target $X \in {A,B}$ when the fault is injected at target $Y \in {A,B}$:

\begin{equation}
S_X^{(Y)} = \frac{1}{|\mathcal{A}^{(Y)}|}
\sum_{i\in\mathcal{A}^{(Y)}}
\mathbb{I}[r(i)=X],
\end{equation}

where $\mathcal{A}^{(Y)}$ is the anchor set selected when target $Y$ is faulted. The proportion is defined as zero if the anchor set is empty.

We define PTSE for each matched pair as

\begin{equation}
\text{PTSE} = \frac{1}{2}
\left[
\left(S_A^{(A)}-S_A^{(B)}\right)
+
\left(S_B^{(B)}-S_B^{(A)}\right)
\right].
\end{equation}

\begin{figure*}[t]
    \centering
    \includegraphics[width=\linewidth]
    {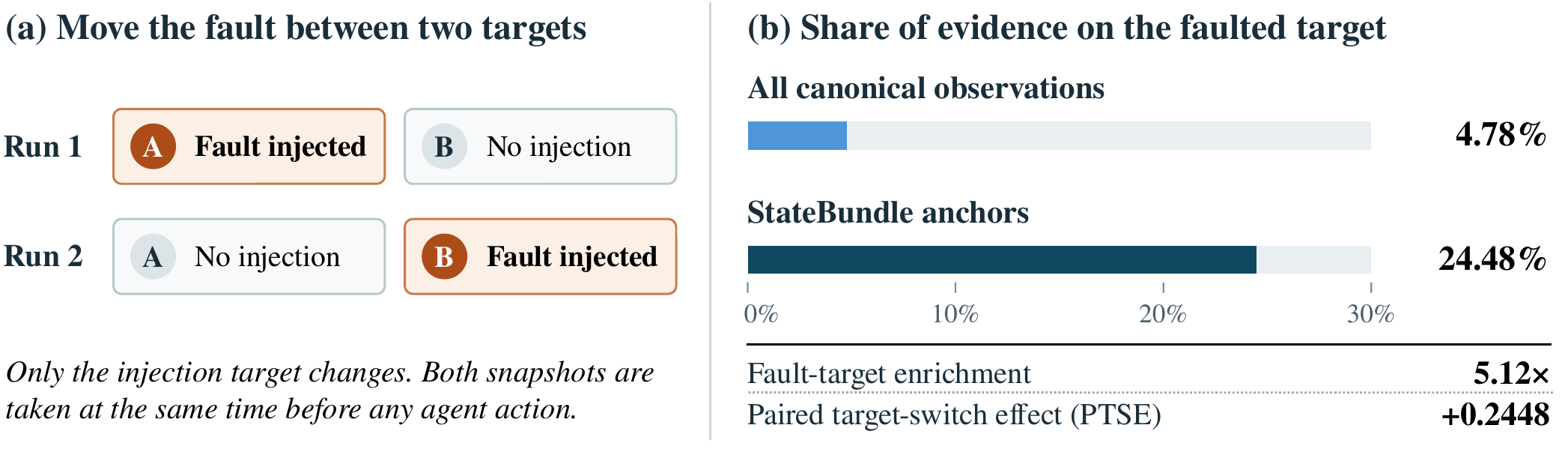}
    \caption{Fault relocation on DC-Bench.
    (a) In each of 50 matched pairs, only the fault
    target changes between runs.
    (b) On average, the faulted target accounts for
    4.78\% of all canonical observations and 24.48\%
    of StateBundle anchors, a $5.12\times$ enrichment.}
    \label{fig:statebundle-fault-relocation}
\end{figure*}

As shown in Table~\ref{tab:fault-relocation}, \statebundle
achieves an FTAS of 24.48\% and a PTSE of 0.2448.
The equality between PTSE and FTAS 
indicates that virtually no anchors are selected from the
opposite fault target, suggesting that anchor allocation
responds to changes in fault location rather than reflecting
a fixed target preference.

As shown in Figure~\ref{fig:statebundle-fault-relocation}, we also report the FIAS of the full canonical observation which is 4.78\%. Despite the diversity regularization that discourages
semantically redundant anchors, \statebundle increases the
fault-target observation share by approximately 5.12 times. These results provide evidence that
\statebundle preferentially selects observations associated
with the fault origin and adapts its anchor selection when
the fault target changes.

\begin{table}[t]
\centering
\caption{
Fault-target relocation results. Results are reported as macro-averages.
}
\label{tab:fault-relocation}
\small
\begin{tabular}{lcc}
\toprule
\textbf{Method}
& \textbf{FTAS (\%) $\uparrow$}
& \textbf{PTSE $\uparrow$} \\
\midrule
\statebundle & 24.48 & 0.2448 \\
\bottomrule
\end{tabular}
\end{table}

\subsection{Uncertainty Analysis of Localization Performance}

As shown in Table~\ref{tab:end_to_end}, \statebundle
achieves slightly lower average localization success
than Full-Canonical, in contrast to its consistent
performance improvements across the other three task
categories (ESFI, root-cause analysis, and mitigation).
To better understand this discrepancy, we analyze the
localization failure patterns and the uncertainty in
the observed performance differences.

Table~\ref{tab:localization-ci} reports
the success-rate difference along with the corresponding 95\% confidence interval estimated via mechanism-level bootstrapping. All ten intervals include zero, so there is no clear evidence of a consistent localization advantage for either setting.

Full-Canonical achieves a localization success rate of 90.2\%
(487/540), compared with 89.6\% (484/540) for \statebundle.
These high success rates leave limited room for further
improvement on many tasks. Moreover, both settings exhibit
the same dominant failure mode, suggesting that localization
performance is constrained by the agents' difficulty in
resolving certain types of causal ambiguity. Specifically,
agents frequently mistake a component affected by fault
propagation for the component where the fault originates.

This difficulty is particularly pronounced for four fault
mechanisms, which collectively account for 87 of the 109
localization failures (79.8\%) across both settings, namely
storage I/O saturation (41/60), placement-policy
misconfiguration (19/60), load-balancer misconfiguration
(16/60), and autoscaler misconfiguration (11/60).
The remaining 22 failures account for only 2.0\% of all
1,080 localization episodes.

Overall, the small difference in average localization success is
consistent with sampling variability. On these tasks, \statebundle
achieves similar average performance while substantially reducing the
telemetry presented to agents.

\begin{table*}[t]
\centering
\small
\caption{
Localization success rates and 95\% confidence intervals
for the difference between \statebundle and Full-Canonical.
}
\label{tab:localization-ci}

\begin{tabular*}{\linewidth}{@{\extracolsep{\fill}}lcccc@{}}
\toprule
\textbf{Agent}
& \textbf{Full-Canonical}
& \textbf{StateBundle}
& \textbf{Difference (pp)}
& \textbf{95\% CI (pp)} \\
\midrule

DeepSeek-V4-Flash-0731
& 83.3\% & 74.1\% & $-9.3$ & $[-24.1,\,+7.4]$ \\

GPT-5.6 Luna
& 88.9\% & 83.3\% & $-5.6$ & $[-14.8,\,+5.6]$ \\

Gemini 3.1 Flash-Lite
& 87.0\% & 90.7\% & $+3.7$ & $[-7.4,\,+14.8]$ \\

Claude Sonnet 5
& 94.4\% & 96.3\% & $+1.9$ & $[-3.7,\,+7.4]$ \\

GPT-5.6 Sol
& 98.1\% & 92.6\% & $-5.6$ & $[-11.1,\,+1.9]$ \\

Claude Opus 5
& 92.6\% & 88.9\% & $-3.7$ & $[-18.5,\,+11.1]$ \\

GPT-6 Astra
& 96.3\% & 98.1\% & $+1.9$ & $[-5.6,\,+11.1]$ \\

\addlinespace[3pt]
\multicolumn{5}{l}{\textit{Codex agents}} \\[2pt]

Codex (GPT-5.6 Luna)
& 85.2\% & 92.6\% & $+7.4$ & $[-5.6,\,+20.4]$ \\

Codex (GPT-5.6 Sol)
& 87.0\% & 90.7\% & $+3.7$ & $[-7.4,\,+14.8]$ \\

Codex (GPT-6 Astra)
& 88.9\% & 88.9\% & $0.0$ & $[-7.4,\,+7.4]$ \\

\bottomrule
\end{tabular*}
\end{table*}

\subsection{Analysis of High-Failure Tasks}
\label{app:high_failure_tasks}

\paragraph{Placement-policy mitigation.}
For placement-policy misconfiguration mitigation, failures are dominated by
incomplete restoration of the effective scheduling state. Agents often repair
the placement strategy while leaving an independent server-allocation cap
unchanged.

\paragraph{Intermittent-server mitigation.}
For intermittent-server mitigation, failures arise primarily from incomplete
containment and insufficient temporal verification. Agents commonly identify
the unstable host but reverse isolation prematurely.

Based on these dominant failure modes, the two tasks suggest a common intrinsic
limitation in \emph{goal-directed planning}. Repairing the placement strategy
and isolating an unstable host are both locally appropriate interventions, but
agents often treat such local success as a stopping criterion without verifying
whether the resulting system state satisfies the complete recovery objective.
This pattern motivates closed-loop decision-making with feedback-driven
replanning, in which agents continuously evaluate recovery progress and revise
their actions until the operational objective is satisfied.

\begin{table*}[!t]
\centering
\small
\caption{
Selected high-failure tasks and the domains involved.
}
\label{tab:high_failure_tasks}
\setlength{\tabcolsep}{4pt}
\renewcommand{\arraystretch}{1.12}
\begin{tabular*}{\linewidth}{@{\extracolsep{\fill}}llc>{\raggedright\arraybackslash}p{0.29\linewidth}@{}}
\toprule
Fault mechanism & Task & Recorded success & Domains involved \\
\midrule

Placement-policy misconfiguration
& Mitigation
& 6.7\%
& Control plane, compute,\newline service performance \\
\addlinespace[2pt]

Intermittent server failure
& Mitigation
& 13.3\%
& Host availability, placement,\newline service performance \\

\bottomrule
\end{tabular*}
\end{table*}

\subsection{Analysis of Common Failure Mechanisms of Claude Opus 5}
\label{app:Failure for Claude}

Although Claude Opus 5 performs strongly on broad external capability
evaluations \citep{artificialanalysis2026index}, it achieves only moderate
performance on \benchmarkname. To characterize the operational behaviors
associated with these outcomes, we conduct a focused case study of recurring
failure patterns in agents backed by Claude Opus 5.

Table~\ref{tab:claude_opus_failure_patterns} summarizes these patterns across all three
trials under both \emph{Full-Canonical} and \statebundle. Each percentage
denotes the proportion of all recorded failed episodes in which the
corresponding pattern is observed, regardless of whether it is the primary
cause of failure. The categories are therefore not mutually exclusive, and
one failed episode may contribute to multiple categories.

\paragraph{Over-inference from downstream symptoms.}
This is the most frequently observed pattern, occurring in nearly half of
the failed episodes. The agent recognizes evidence generated downstream of
the actual fault but interprets these symptoms as an additional or
alternative root cause without sufficient supporting evidence.

For example, the agent observes an explicit load-balancer imbalance alert,
84.46\% unhealthy routing, and a reduction in service capacity from
24,000 to 1,184 requests/s, yet additionally concludes that there is a
``simultaneous compute resource failure.'' The capacity reduction is
consistent with the observed routing impairment and does not, by itself,
establish a separate compute failure. This case illustrates the importance
of distinguishing downstream consequences from independent causes and
testing additional hypotheses against the available evidence.

\paragraph{Inadequate temporal reasoning over evolving system states.}
This pattern arises when the agent attributes an incident to a condition
that already existed during healthy operation, without identifying the
change that explains the onset of the anomaly.

For example, the agent attributes a power-budget incident to concentrated
workload placement. However, the same placement was already present at
$t=0$, while rack power remained approximately 1.35~kW throughout the
healthy baseline. Concentrated placement may still be a contributing
condition, but its presence alone does not explain why the violation
emerged later. The diagnosis therefore requires an explicit comparison
between the baseline and incident states to distinguish persistent
conditions from fault-induced changes.

\begin{table}[t]
\centering
\caption{Failure patterns for Claude Opus 5.}
\label{tab:claude_opus_failure_patterns}
\footnotesize
\setlength{\tabcolsep}{3pt}
\renewcommand{\arraystretch}{1.1}
\begin{tabularx}{\linewidth}{@{}>{\raggedright\arraybackslash}Xrrr@{}}
\toprule
Failure pattern & Episodes & Total & Percentage \\
\midrule
Over-inference from downstream symptoms &
58 & 129 & 44.96\% \\
\addlinespace[2pt]
Inadequate temporal reasoning over evolving system states &
18 & 129 & 13.95\% \\
\addlinespace[2pt]
Premature termination before stable recovery is established &
22 & 129 & 17.05\% \\
\bottomrule
\end{tabularx}
\end{table}

\paragraph{Premature termination before stable recovery is established.}
This pattern occurs when an agent improves part of the system but
terminates before verifying that the remaining bottlenecks and
operational violations have been resolved. It also reflects a tendency to equate locally appropriate interventions with successful end-to-end recovery, a behavior that also recurs in the high-failure tasks shared across agents discussed in
Appendix~\ref{app:high_failure_tasks}.

For example, in a network-congestion mitigation episode, the agent
improves compute allocation and drains the request queue, but submits
while mean latency and network congestion remain high:
\begin{equation}
\begin{aligned}
    \text{mean latency}&=4511.38~\mathrm{ms},\\
    \text{network congestion}&=30.3611.
\end{aligned}
\end{equation}
Clearing the queue demonstrates a local improvement, not complete
end-to-end recovery. The remaining network impairment requires further
investigation and intervention, followed by verification that recovery
persists over time.

These findings suggest that model capability alone may not translate into
effective data-center operation. Improving the overall agent architecture
and operational workflow is therefore a promising complement to advances
in the underlying models.

\FloatBarrier